%% file: Song.tex
\documentclass[letterpaper]{article} 
\usepackage{aaai2027}  
\usepackage[hyphens]{url}  
\usepackage{graphicx} 
\usepackage{natbib}  
\usepackage{caption} 
\usepackage{algorithm}
\usepackage{algorithmic}

\usepackage[table]{xcolor}
\usepackage{multirow}

\usepackage{newfloat}
\usepackage{listings}
\DeclareCaptionStyle{ruled}{labelfont=normalfont,labelsep=colon,strut=off} 
\floatstyle{ruled}
\newfloat{listing}{tb}{lst}{}
\floatname{listing}{Listing}

\usepackage{booktabs}
\usepackage{amsmath} 
\usepackage{bm}
\usepackage{tabularx}
\usepackage{array}
\title{The Relevance Trap: \\Self-Confirmation Drives Hallucination in Visual Token Pruning}
\author{
    Chaehee Song, Seokil Ham, Wonjun Lee, Changick Kim\corresponding
}
\affiliations{
    Korea Advanced Institute of Science and Technology (KAIST)\\

    \{chaehee.song, gkatjrdlf, dpenguin, changick\}@kaist.ac.kr
}

\begin{document}

\maketitle

\begin{abstract}
Visual token pruning reduces the inference cost of multimodal large language models by keeping only a subset of visual tokens, and instruction relevance is widely regarded as an effective criterion for selecting them. 
We identify a counterintuitive failure mode of this criterion, which we call \textit{self-confirmation}.
Even when the queried object is absent, high-relevance tokens may capture query-aligned cues while broader scene context is discarded, leaving the model with evidence biased toward the queried premise.
The model then confirms that premise rather than verifying it, turning grounded negatives into hallucinated positives.
Whereas prior work has primarily framed token pruning as a remedy for hallucination, we show that relevance pruning can itself induce hallucination at the evidence-selection stage.
This failure intensifies as relevance concentrates on a smaller subset of tokens, yet aggregate metrics can conceal it: at a 64-token budget, relevance-only pruning matches the full-token model's F1 while nearly doubling its false positives. 
To mitigate self-confirmation, we introduce SHARP, a training-free, concentration-adaptive pruning method that restores complementary context and attenuates dominant query-aligned cues. 
SHARP reduces false-positive hallucinations without merely shifting errors toward omission.
As pruning methods approach full-token aggregate performance, their hallucination--omission balance becomes increasingly important, motivating separate reporting and application-dependent control of both error types.
Code is available at https://github.com/chssong/relevance-trap.
\end{abstract}

\section{Introduction}
As Multimodal Large Language Models (MLLMs)~\cite{bai2025qwen3, chen2024far, liu2024llavanext, team2024gemini} increasingly process high-resolution images and long visual contexts, the hundreds to thousands of visual tokens they encode incur substantial inference cost. Since visual tokens contribute unequally to any given task, visual token pruning has become a widely studied approach to reducing this cost. Existing criteria differ mainly in what they preserve, including attention-based saliency~\cite{chen2024image}, diversity-based coverage~\cite{alvar2025divprune}, and instruction relevance~\cite{zhang2024sparsevlm, huang2024ivtp}. Among these, instruction relevance is particularly appealing: keeping the tokens most relevant to the question should, in principle, preserve the evidence required to answer it, and such methods report strong performance even under aggressive budgets. We show, however, that relevance-based selection can systematically induce hallucination.

\begin{figure}[t]
    \centering
    \includegraphics[width=\linewidth]{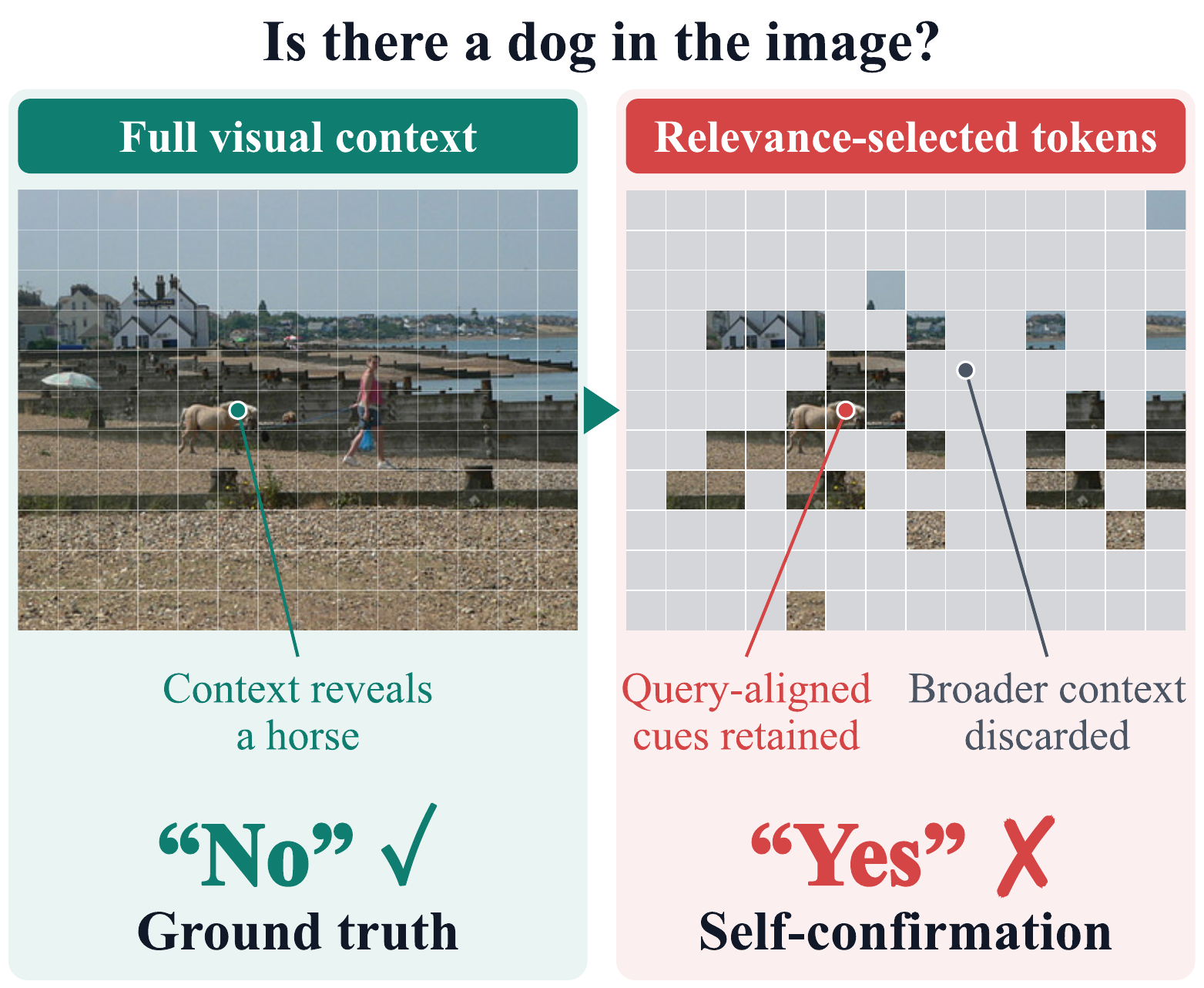}
    \caption{Self-confirmation. For an absent object, relevance-based selection retains query-aligned cues but discards the broader context that could disconfirm the query, yielding a hallucinated ``Yes'' where the ground truth is ``No''.}
    \label{figure1:concept}
\end{figure}

We call this failure mode \emph{self-confirmation}. Even when the queried object is absent, high-relevance tokens may capture cues visually similar to or co-occurring with it. Relevance pruning preferentially retains these cues while discarding the broader context that could disconfirm the queried premise. Left with this one-sided view, the model confirms the premise rather than verifying it against the scene, producing a false-positive hallucination in which a grounded ``No'' becomes a ``Yes'' (Figure~\ref{figure1:concept}). Unlike generation-side accounts that attribute hallucination to weakened visual conditioning or over-trust during decoding~\cite{huang2024opera, favero2024multi}, self-confirmation arises earlier, at the evidence-selection stage: the retained evidence is not merely incomplete but biased toward the queried premise.

This selection-induced bias intensifies as relevance mass concentrates on a smaller subset of visual tokens. We quantify this tendency using relevance concentration, defined as one minus the normalized entropy of query-relevance scores. Across negative examples, the false-positive rate rises from $0.09$ in the lowest-concentration decile to $0.48$ in the highest. This strong association suggests that relevance concentration can serve as a measurable indicator of self-confirmation risk. 

Yet aggregate metrics can hide rising false positives when fewer false negatives offset them.
At a 64-token budget, relevance-only pruning matches the full-token model's F1 ($84.2$ vs.~$84.2$) despite nearly doubling false positives ($133\!\rightarrow\!232$).
Saliency-only pruning exhibits the reverse trade-off, reducing hallucinations at the cost of substantially more omissions.
These errors are not interchangeable: a false negative omits present content, whereas a false positive invents absent content and presents it as visually grounded.
Therefore, aggregate scores alone cannot determine whether pruning genuinely improves grounding or merely redistributes errors between hallucination and omission.

To address this failure, we introduce SHARP (\textbf{S}elf-confirmation and \textbf{H}allucination-\textbf{A}ware \textbf{R}elevance visual token \textbf{P}runing), a training-free, concentration-adaptive method that mitigates self-confirmation at the evidence-selection stage. Unlike prior work that frames token pruning as a remedy for hallucination~\cite{liu2025patchprune, sun2025prunehal}, SHARP targets hallucination induced by relevance pruning itself. Starting from an initial relevance-selected set, SHARP replaces its lower-ranked tail with complementary context and attenuates dominant query-aligned tokens rather than discarding them. Both components scale with relevance concentration, enabling stronger correction as self-confirmation risk increases. SHARP reduces false-positive hallucinations without merely trading them for omissions. Removing either component raises false positives toward the relevance-only level while barely changing F1, supporting the proposed mechanism. 
Together, these findings establish self-confirmation as a distinct selection-induced failure mode and call for evaluating pruning beyond aggregate metrics: hallucination and omission should be reported separately, with their trade-off controlled according to application-specific error costs.

\begin{figure}[t]
    \centering
    \includegraphics[width=0.95\linewidth]{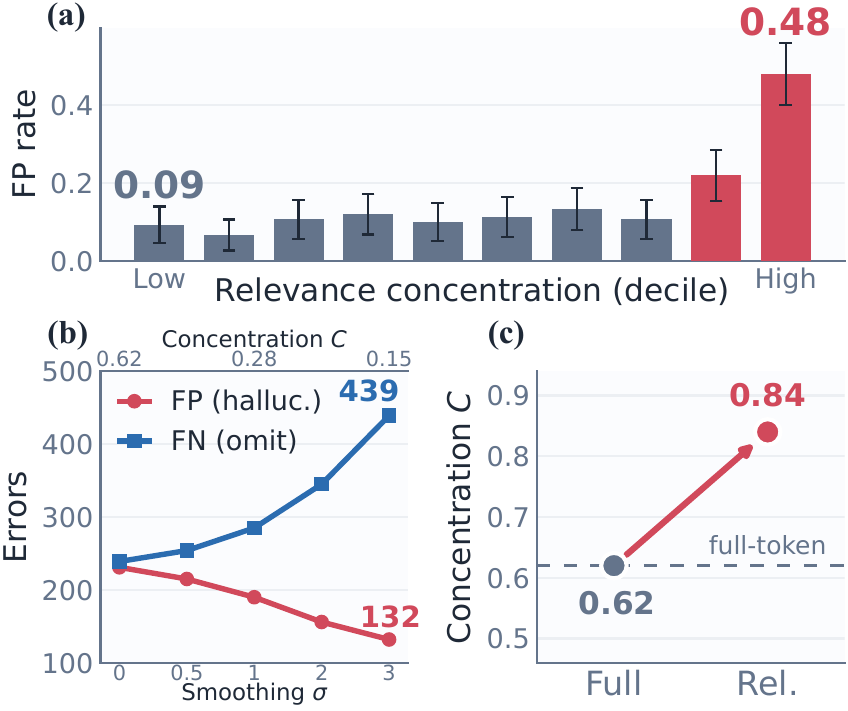}
    \caption{LLaVA-1.5-7B on POPE-adversarial at 64 tokens. (a) Under relevance-only selection, FP rate rises with concentration; error bars show 95\% CIs. (b) With image and question fixed, stronger Gaussian smoothing of the relevance map lowers concentration ($0.62\!\rightarrow\!0.15$) and FP, but increases FN. (c) Relevance pruning raises the concentration of the retained set above the full-token level.}
    \label{figure2:obs1}
\end{figure}

\section{Related Work}
\paragraph{Visual Token Pruning.}

Visual token pruning methods differ in what they preserve, including attention-based saliency~\cite{chen2024image}, diverse scene coverage~\cite{alvar2025divprune, shang2025llava, yang2025visionzip}, and instruction relevance~\cite{zhang2024sparsevlm, huang2024ivtp}. Hybrid methods combine these criteria; for example, VisPruner~\cite{zhang2025beyond} pairs saliency with redundancy removal, while CDPruner~\cite{zhang2026beyond} augments instruction-aware selection with diversity.
AdaFV~\cite{han2025adafv} and ZSPAPrune~\cite{zhang2025zspaprune} likewise combine relevance with saliency or diversity, and DART~\cite{wen2025stop} keeps tokens with low duplication to selected pivots. QuietPrune~\cite{gao2026quietprune} preserves context by aggregating discarded tokens. Unlike these methods, SHARP uses relevance concentration as a signal of false-positive risk to jointly control context restoration and attenuation of dominant query-aligned tokens.

Instruction-aware methods are motivated by the assumption that query-aligned tokens preserve the evidence required for the current task, an intuition reinforced by their strong aggregate performance under aggressive token budgets~\cite{zhang2024sparsevlm,huang2024ivtp,zhang2026beyond}.
However, existing evaluations primarily assess whether aggregate F1 or accuracy is preserved under token reduction. Such scores are often taken as evidence that a selection criterion retains the evidence required for the task, but they do not reveal how selection reshapes the model's error behavior.

\paragraph{Hallucination.}
Hallucinations---outputs that are not supported by the visual input~\cite{bai2024hallucination}---have mostly been studied under the assumption that the model receives the full visual representation.
Within this setting, hallucination has been attributed to language priors, weakened visual conditioning, and over-trust during decoding, motivating generation-time interventions~\cite{leng2024mitigating, favero2024multi, huang2024opera}. Training-based methods instead employ contrastive learning and preference alignment~\cite{jiang2024hallucination, yu2024rlhf, zhao2023beyond}. 

Visual token pruning breaks this fixed-evidence assumption because hallucination can depend not only on how evidence is interpreted, but also on which evidence survives selection. Recent pruning-based mitigation methods treat token selection as a means of reducing hallucination~\cite{liu2025patchprune, sun2025prunehal}. 
Relatedly, EAZY~\cite{che2025hallucinatory} zeroes out image tokens linked to hallucinated objects, and One Token, Two Fates~\cite{fa2026one} manipulates retained and removed visual tokens to mitigate hallucination.
In contrast, we show that selection can itself induce hallucination by concentrating retained evidence on query-supporting cues.

\section{Observations}
We analyze how aggressive visual token pruning reshapes model errors by separating false-positive hallucination (FP) from false-negative omission (FN). We first show that hallucination rises as query relevance grows more concentrated on a small subset of tokens (Observation~1), then demonstrate that relevance- and saliency-driven pruning induce opposite error profiles (Observation~2). Unless otherwise noted, we evaluate LLaVA-1.5-7B~\cite{liu2024improved} on the POPE-adversarial split~\cite{li2023evaluating} with 64 retained tokens.

\subsection{Observation 1: Hallucination Rises with Relevance Concentration}

We first quantify how query relevance is distributed across the image. Let $r_1,\dots,r_N$ denote the query-relevance scores of the $N$ visual tokens, computed as the min-max normalized negative CLIP cosine similarity between each visual token and the query.
We normalize them into a distribution:
\begin{equation}
    p_i = \frac{\exp(r_i / \tau)}{\sum_{j=1}^{N} \exp(r_j / \tau)},
    \label{eq:norm}
\end{equation}
where $\tau$ is fixed to $0.05$ unless otherwise noted (Supp.~E). Relevance concentration is then defined as one minus the normalized entropy:
\begin{equation}
    C_{\mathrm{full}} = 1 - \frac{-\sum_{i=1}^{N} p_i \log p_i}{\log N}.
    \label{eq:conc}
\end{equation}
$C_{\mathrm{full}}$ approaches $0$ when relevance is uniformly distributed and $1$ when a few tokens dominate. Under a concentrated distribution, top-ranked pruning is therefore likely to produce a retained set dominated by a few query-aligned cues.

For each absent-object question, we compute $C_{\mathrm{full}}$ from all pre-pruning tokens, divide the questions into ten equal-sized concentration bins, and report false-positive rates under relevance-based pruning. Figure~\ref{figure2:obs1}(a) shows that the rate rises from $0.09$ in the lowest-concentration bin to $0.48$ in the highest. These results support concentration as a measurable pre-pruning indicator of self-confirmation risk.

To control for sample difficulty, we apply Gaussian smoothing to the relevance map before selection while evaluating the same image--question pairs at a fixed token budget. In Figure~\ref{figure2:obs1}(b), stronger smoothing monotonically reduces concentration ($0.62\!\rightarrow\!0.15$) and FP ($232\!\rightarrow\!132$), but increases FN ($241\!\rightarrow\!439$). This monotonic within-sample pattern links the hallucination--omission trade-off to concentration rather than to sample difficulty.
Full results are reported in the Supplementary material (Supp.~B).

\begin{figure*}[t]
    \centering
    \includegraphics[width=0.95\textwidth]{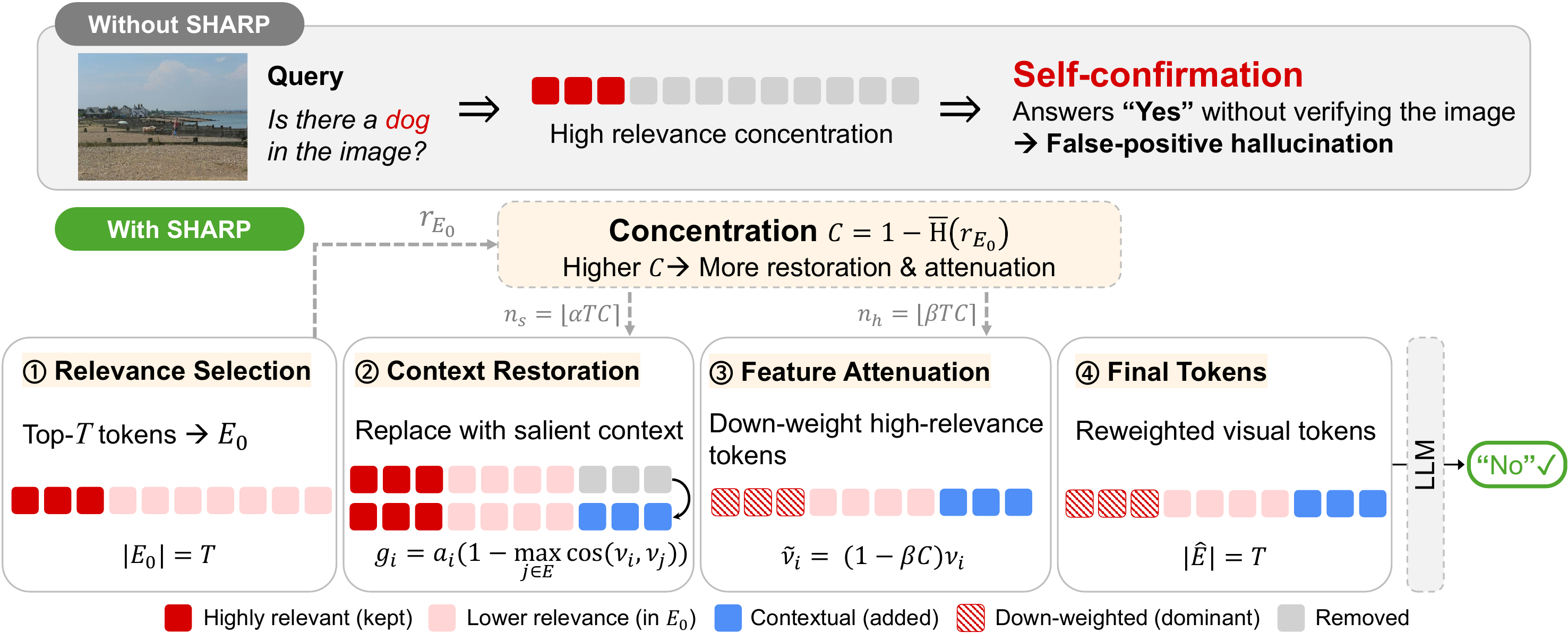}
    \caption{Overview of SHARP. Top: concentrated relevance leaves only query-aligned cues, yielding ``Yes'' for an absent object. Bottom: SHARP swaps $E_0$'s low-relevance tail for salient context and down-weights dominant tokens, both quotas scaled by $C$.}
    \label{figure3:method}
\end{figure*}

\subsection{Observation 2: Relevance and Saliency Induce Opposite Error Profiles}

Table~\ref{table1:obs2} compares representative pruning strategies at 64 tokens against the full-token model. Relevance-only pruning concentrates the retained set beyond the full-token level (Figure~\ref{figure2:obs1}(c)) and shifts errors toward hallucination: FP rise ($133\!\rightarrow\!232$; McNemar's test~\cite{mcnemar1947note}, $p<0.001$), while FN fall and the Yes ratio increases. Total errors rise ($446\!\rightarrow\!473$), yet F1 remains unchanged at $84.2$, masking the increase and the shift in error type.
In contrast, Saliency-only pruning fails in the opposite direction: FP fall to $100$, FN rise to $515$, and the Yes ratio drops to $36.2\%$. Aggregate F1 obscures both shifts.
Relevance-only's excess FP persists under RePOPE relabeling~\cite{neuhaus2025repope} after ambiguous items are excluded, with $203$ FP compared with $109$ for the full-token model (Supp.~G).

One possible explanation for the false-positive increase is redundancy among the retained query-relevant tokens, i.e., near-duplicate cues. CDPruner, which adds instruction-conditioned diversity, remains close to Relevance-only in both FP ($217$ vs.~$232$; $p{=}0.10$) and FN ($244$ vs.~$241$; $p{=}0.50$). Likewise, VisPruner remains omission-heavy despite adding diversity to saliency-based selection. Thus, diversity reverses neither error profile, suggesting that redundancy alone cannot explain self-confirmation.
A second consideration is whether correcting model-induced attention priors yields a better error balance. 
PriorTR~\cite{chen2026priortr} provides a complementary comparison: it lowers FP to $70$ but raises FN to $550$ (vs.\ $313$ for the full model), with a Yes ratio of $34.0\%$ and $620$ total errors, the highest in Table~\ref{table1:obs2}. In this setting, prior correction shifts errors toward omission rather than restoring the full-token balance.
Nor does a general ``Yes'' bias suffice:
relative to the full model, Relevance-only's excess FP grows across POPE random, popular, and adversarial splits ($+34$/$+66$/$+99$), unlike Saliency-only ($+3$/$-32$/$-33$). 
This criterion-specific divergence is difficult to explain by a shared affirmative bias.
Because these splits differ only in negative-question sampling, the additional $+33$ rise from the popular split (frequency-selected negatives) to the adversarial split (co-occurrence-selected negatives) further implicates evidence selection (Supp.~G).
Token scarcity fares no better: increasing the budget from $64$ to $192$ reduces Saliency-only FN ($515\!\rightarrow\!307$), whereas Relevance-only FP fall only slightly ($232\!\rightarrow\!212$) and remain well above the full-token baseline of $133$ (Table~\ref{table1:main}). Thus, retaining more tokens substantially alleviates saliency-induced omission, while relevance-induced hallucination persists across the evaluated budgets.

Together, these results make redundancy, a general affirmative bias, and token scarcity insufficient explanations on their own, and attention-prior correction does not restore the full-token balance.
They are consistent with relevance pruning over-representing top-ranked tokens that are distinct yet jointly query-aligned, suggesting that self-confirmation depends on which evidence survives, not merely how much. 
This motivates a pruning approach that mitigates self-confirmation while preserving the evidence needed to recognize present objects.


\begin{table}[t]
\centering
\small
\setlength{\tabcolsep}{3pt}
\begin{tabular}{l|ccccc}
  \toprule
    Method & \textbf{FP $\downarrow$} & \textbf{FN $\downarrow$} & \textbf{Yes(\%)} & \textbf{Acc $\uparrow$} & \textbf{F1 $\uparrow$}  \\
    \midrule
    \rowcolor{gray!20}
    \multicolumn{6}{c}{\it{Full Model, All 576 Tokens (100\%)}}\\
    LLaVA-1.5-7B & 133 & 313 & 44.0 & 85.1 & 84.2 \\
    \midrule
    \rowcolor{gray!20}
    \multicolumn{6}{c}{\it{Retain 64 Tokens \textcolor{green!60!black}{($\downarrow$ 88.9\%)}}}\\
    Relevance-only & 232 & 241 & 49.7 & 84.2 & 84.2 \\
    CDPruner {\scriptsize\ensuremath{(\mathrm{NeurIPS25})}} & 217 & 244 & 49.1 & 84.6 & 84.5 \\
    \arrayrulecolor{gray!35}
    \midrule
    \arrayrulecolor{black}
    Saliency-only & 100 & 515 & 36.2 & 79.5 & 76.2 \\
    VisPruner {\scriptsize\ensuremath{(\mathrm{ICCV25})}} & 124 & 441 & 39.4 & 81.2 & 78.9  \\
    \arrayrulecolor{gray!35}
    \midrule
    \arrayrulecolor{black}
    PriorTR {\scriptsize\ensuremath{(\mathrm{ECCV26})}} & 70 & 550 & 34.0 & 79.3 & 75.4 \\
  \bottomrule
\end{tabular}
\caption{LLaVA-1.5-7B on POPE-adversarial at 64 tokens. Relevance-driven methods shift errors toward hallucination; saliency- and prior-driven methods toward omission.}
\label{table1:obs2}
\end{table}

\section{Method}
\label{sec:method}
Our observations motivate three requirements. 
The correction strength should increase with relevance concentration but remain restrained when relevance is diffuse; broader context should be restored to enable verification; and dominant query-aligned tokens should be attenuated rather than removed to avoid increasing omission.

To this end, we introduce SHARP, a training-free pruning method built on a top-$T$ relevance-selected set $E_0$ (Figure~\ref{figure3:method}). SHARP measures its concentration and adaptively replaces its lower-ranked tail with salient, complementary context while attenuating dominant query-aligned tokens. To avoid computing LLM attention over all visual tokens, it uses CLIP-based query relevance~\cite{radford2021learning} as a lightweight proxy for LLM query-to-image attention, supported by layer-wise Spearman correlations (Supp.~D).

\subsection{Concentration-Adaptive Control}
For each sample, SHARP measures relevance concentration within the initially selected set:
\begin{equation}
    C_{\mathrm{sel}}=1-\bar{H}(r_{E_0}),
    \label{eq:selected_conc}
\end{equation}
where $\bar{H}(r_{E_0})$ denotes normalized entropy of the relevance distribution obtained by re-applying min-max normalization within $E_0$ and then the same softmax normalization as in Eq.~\ref{eq:norm}. Unlike $C_{\mathrm{full}}$ in Observation~1, $C_{\mathrm{sel}}$ is computed within $E_0$, the evidence actually retained under relevance pruning. Top-$T$ selection substantially sharpens this distribution (mean $C_{\mathrm{sel}}\!=\!0.84$ vs.\ $C_{\mathrm{full}}\!=\!0.62$), so $C_{\mathrm{sel}}$ more directly reflects the dominance of query-aligned cues that SHARP seeks to mitigate. Supp.~C further shows that the relevance-only FP rate rises sharply in the highest $C_{\mathrm{sel}}$ decile ($0.29$ vs.\ $\approx\!0.13$ elsewhere); we therefore adopt $C_{\mathrm{sel}}$ as the control signal, denoted $C$ hereafter.

The replacement and attenuation quotas are
\begin{equation}
    n_s=\left\lfloor\alpha TC\right\rceil,
    \qquad
    n_h=\left\lfloor\beta TC\right\rceil,
    \label{eq:adaptive_quotas}
\end{equation}
respectively, where $\alpha$ and $\beta$ control context restoration and attenuation, and $\lfloor\cdot\rceil$ denotes rounding to the nearest integer. Both quotas scale with $C$, so SHARP intervenes more strongly as the selected evidence concentrates and less when it is diffuse. 
Performance remains stable near the chosen $(\alpha,\beta)$ values; increasing either coefficient generally reduces FP at the cost of higher FN (Supp.~E).

\subsection{Restoring Context for Verification}
A high $C$ indicates that a small subset of $E_0$ carries most of the relevance mass, making the lower-ranked tail more replaceable. When relevance is diffuse, however, lower-ranked tokens may carry useful evidence, so aggressive replacement risks increasing omission. 
SHARP therefore removes the $n_s$ least-relevant tokens from $E_0$ to form the retained relevance core $E$.
Each candidate token $i\notin E_0$ is scored by
\begin{equation}
    g_i = a_i \left(1-\max_{j\in E}\cos(v_i,v_j)\right),
    \label{eq:context_score}
\end{equation}
where $a_i$ denotes an attention-based visual saliency score and $v_i$ the projected visual embedding of token $i$. The saliency term prioritizes visually informative regions, while the similarity penalty favors candidates that are nonredundant with the retained core. SHARP adds the $n_s$ highest-scoring candidates to $E$ to form the final set $\hat{E}$; all scores are computed once against the fixed core rather than updated greedily.

Whereas CDPruner conditions diversity on instruction relevance within a single selection objective, SHARP replaces a concentration-dependent portion of an initial relevance-selected set with tokens scored by visual saliency and novelty relative to the retained core. Rather than explicitly seeking evidence that contradicts the queried premise, it restores salient, complementary scene context for premise verification. Ablating this restoration component increases FP (Table~\ref{table:ablation}), supporting its role in mitigating self-confirmation.

\begin{table}[t]
\centering
\small
\setlength{\tabcolsep}{3pt}
\begin{tabular}{l|ccccc}
  \toprule
    \textbf{Method} & \textbf{F1 $\uparrow$} & \textbf{Acc $\uparrow$} & \textbf{FP $\downarrow$} & \textbf{FN $\downarrow$} & \textbf{Yes(\%)} \\
    \midrule
    \rowcolor{gray!20}
    \multicolumn{6}{c}{\it{Full Model, All 576 Tokens (100\%)}}\\
    LLaVA-1.5-7B & 84.2 & 85.1 & 133 & 313 & 44.0  \\


    \midrule
    \rowcolor{gray!20}
    \multicolumn{6}{c}{\it{Retain 192 Tokens \textcolor{green!60!black}{($\downarrow$ 66.7\%)}}}\\
    Relevance-only & 84.3 & 84.5 & 212 & 253 & 48.6 \\
    CDPruner {\scriptsize\ensuremath{(\mathrm{NeurIPS25})}} & 84.9 & 85.1 & 195 & 251 & 48.1 \\
    Saliency-only & 83.5 & 84.3 & 163 & 307 & 45.2 \\
    VisPruner {\scriptsize\ensuremath{(\mathrm{ICCV25})}} & 83.7 & 84.3 & 175 & 295 & 46.0 \\
    \rowcolor{blue!8}
    \textbf{SHARP} (Ours) & 84.7 & 85.1 & 184 & 263 & 47.4 \\
    
    \midrule
    \rowcolor{gray!20}
    \multicolumn{6}{c}{\it{Retain 128 Tokens \textcolor{green!60!black}{($\downarrow$ 77.8\%)}}}\\
    Relevance-only & 84.3 & 84.5 & 220 & 246 & 49.1 \\
    CDPruner {\scriptsize\ensuremath{(\mathrm{NeurIPS25})}} & 84.7 & 84.8 & 211 & 244 & 48.9 \\
    Saliency-only & 81.2 & 82.6 & 148 & 373 & 42.5 \\
    VisPruner {\scriptsize\ensuremath{(\mathrm{ICCV25})}} & 82.0 & 83.1 & 159 & 348 & 43.7 \\
    \rowcolor{blue!8}
    \textbf{SHARP} (Ours) & 84.8 & 85.2 & 179 & 264 & 47.2 \\

    \midrule
    \rowcolor{gray!20}
    \multicolumn{6}{c}{\it{Retain 64 Tokens \textcolor{green!60!black}{($\downarrow$ 88.9\%)}}}\\
    Relevance-only & 84.2 & 84.2 & 232 & 241 & 49.7 \\
    CDPruner {\scriptsize\ensuremath{(\mathrm{NeurIPS25})}} & 84.5 & 84.6 & 217 & 244 & 49.1 \\
    Saliency-only & 76.2 & 79.5 & 100 & 515 & 36.2 \\
    VisPruner {\scriptsize\ensuremath{(\mathrm{ICCV25})}} & 78.9 & 81.2 & 124 & 441 & 39.4 \\
    \rowcolor{blue!8}
    \textbf{SHARP} (Ours) & 85.0 & 85.4 & 180 & 258 & 47.4 \\
  \bottomrule
\end{tabular}
\caption{POPE-adversarial results for LLaVA-1.5-7B across visual token budgets. Against relevance-driven baselines, SHARP lowers FP while maintaining competitive F1.}
\label{table1:main}
\end{table}

\subsection{Regulating Dominant Query Evidence}
Restoring context alone does not limit the influence of the dominant query-aligned tokens, while removing them risks discarding useful evidence and increasing omission.
SHARP therefore attenuates rather than removes them. After context restoration, it selects the $n_h$ most relevant tokens in the core $E$ and scales their embeddings as 
\begin{equation} 
    \widetilde{v}_i = (1-\beta C)v_i,
\end{equation}
while leaving all other retained embeddings unchanged. A single coefficient $\beta$ controls the number of attenuated tokens and the per-token attenuation strength, both of which grow with $C$.
Combined with restoration, this attenuation curbs dominance, not evidence, aiming to reduce hallucination without merely shifting errors toward omission; ablation and layer-wise analysis test its contribution and propagation.

\section{Experiments}

\subsection{Experimental Setup}
\paragraph{Models.}
Our main experiments use LLaVA-1.5-7B, a widely adopted backbone in visual token pruning. To assess cross-architecture generalization, we further test Qwen3-VL-8B~\cite{bai2025qwen3} and LLaVA-NeXT-7B~\cite{liu2024llavanext}, both with input-dependent token counts. We also evaluate SHARP on the larger LLaVA-NeXT-34B in Supp.~F.

\paragraph{Baselines.}
We pair each criterion-only baseline with a representative published method to test whether the identified failure modes persist in practice. Relevance-only retains the top-$T$ tokens by relevance, while CDPruner~\cite{zhang2026beyond} adds instruction-conditioned diversity. Saliency-only retains the top-$T$ tokens by attention, while VisPruner~\cite{zhang2025beyond} adds diversity to attention-based selection. We further compare with recent pruning methods, including PriorTR~\cite{chen2026priortr}, DivPrune~\cite{alvar2025divprune}, SparseVLM~\cite{zhang2024sparsevlm}, and FastV~\cite{chen2024image}.

\begin{table}[!t]
\centering
\small
\setlength{\tabcolsep}{3pt}
\begin{tabular}{l|ccccc}
  \toprule
    \textbf{Method} & \textbf{FP $\downarrow$} & \textbf{FN $\downarrow$} & \textbf{aAcc $\uparrow$} & \textbf{qAcc $\uparrow$} & \textbf{fAcc $\uparrow$} \\
    \midrule
    \rowcolor{gray!20}
    \multicolumn{6}{c}{\it{Full Model, All 576 Tokens (100\%)}}\\
    LLaVA-1.5-7B & 338 & 118 & 52.1 & 16.7 & 22.8 \\
    \midrule
    \rowcolor{gray!20}
    \multicolumn{6}{c}{\it{Relevance-driven} \textcolor{green!60!black}{($\downarrow$ 88.9\%)}}\\
    Relevance-only & 361 & 127 & 48.7 & 12.1 & 18.5 \\
    CDPruner {\scriptsize\ensuremath{(\mathrm{NeurIPS25})}} & 362 & 119 & 49.4 & 12.5 & 20.2 \\
    \midrule
    \rowcolor{gray!20}
    \multicolumn{6}{c}{\it{Saliency-driven} \textcolor{green!60!black}{($\downarrow$ 88.9\%)}}\\
    Saliency-only & 334 & 136 & 50.6 & 16.0 & 23.4 \\
    VisPruner {\scriptsize\ensuremath{(\mathrm{ICCV25})}} & 336 & 136 & 50.4 & 16.3 & 22.5 \\
    \midrule
    \rowcolor{gray!20}
    \multicolumn{6}{c}{\it{Prior-aware} \textcolor{green!60!black}{($\downarrow$ 88.9\%)}}\\
    PriorTR {\scriptsize\ensuremath{(\mathrm{ECCV26})}} & 337 & 132 & 50.7 & 15.8 & 20.8 \\
    \midrule
    \rowcolor{blue!8}
    \textbf{SHARP} (Ours) & 344 & 127 & 50.5 & 15.8 & 22.5 \\
  \bottomrule
\end{tabular}
\caption{HallusionBench for LLaVA-1.5-7B at 64 tokens (951 image questions). As on POPE, relevance-driven pruning adds mainly FP; saliency-driven pruning, mainly FN.}
\label{table3:hallusion}
\end{table}

\begin{table}[!t]
\centering
\small
\setlength{\tabcolsep}{3pt}
\begin{tabular}{l|c@{\hspace{10pt}}cccc}
  \toprule
    \multirow{2}{*}{\textbf{Method}} & \multicolumn{2}{c}{\textbf{CHAIR}} & \multirow{2}{*}{\textbf{Recall $\uparrow$}} & \multicolumn{2}{c}{\textbf{Per caption}} \\
    \cmidrule(lr){2-3} \cmidrule(lr){5-6}
     & $\bm{s\downarrow}$ & $\bm{i\downarrow}$ & & \textbf{Objs.} & \textbf{Words} \\
    \midrule
    \rowcolor{gray!20}
    \multicolumn{6}{c}{\it{Full Model, All 576 Tokens (100\%)}}\\
    LLaVA-1.5-7B & 51.2 & 14.7 & 78.5 & 7.8 & 91.3 \\
    \midrule
    \rowcolor{gray!20}
    \multicolumn{6}{c}{\it{Relevance-driven} \textcolor{green!60!black}{($\downarrow$ 88.9\%)}}\\
    Relevance-only & 54.2 & 17.3 & 71.8 & 7.7 & 92.2 \\
    CDPruner {\scriptsize\ensuremath{(\mathrm{NeurIPS25})}} & 59.8 & 18.5 & 77.4 & 7.9 & 91.8 \\

    \midrule
    \rowcolor{gray!20}
    \multicolumn{6}{c}{\it{Saliency-driven} \textcolor{green!60!black}{($\downarrow$ 88.9\%)}}\\
    Saliency-only & 48.6 & 15.5 & 68.6 & 7.4 & 86.1 \\
    VisPruner {\scriptsize\ensuremath{(\mathrm{ICCV25})}} & 53.4 & 16.9 & 73.0 & 7.5 & 86.6 \\

    \midrule
    \rowcolor{gray!20}
    \multicolumn{6}{c}{\it{Prior-aware} \textcolor{green!60!black}{($\downarrow$ 88.9\%)}}\\
    PriorTR {\scriptsize\ensuremath{(\mathrm{ECCV26})}} & 39.6 & 13.2 & 69.1 & 7.0 & 83.0 \\
    \midrule
    \rowcolor{blue!8}
    \textbf{SHARP} (Ours) & 49.8 & 15.5 & 72.5& 7.7 & 90.8 \\
  \bottomrule
\end{tabular}
\caption{CHAIR results for LLaVA-1.5-7B at 64 tokens. Lower CHAIR can accompany lower recall and shorter captions, conflating grounding with conservative generation. $s$/$i$: sentence/instance level.}
\label{table2:chair}
\end{table}

\begin{table}[t]
\centering
\small
\setlength{\tabcolsep}{4pt}
\begin{tabularx}{\columnwidth}{
>{\raggedright\arraybackslash}p{0.40\columnwidth}
|
*{3}{>{\centering\arraybackslash}X}
}
  \toprule
    \textbf{Method} & \textbf{GQA} & \textbf{SQA}\textsuperscript{Img} & \textbf{MMB} \\
    \midrule
    \rowcolor{gray!20}
    \multicolumn{4}{c}{\it{Full Model, All 576 Tokens (100\%)}}\\
    LLaVA-1.5-7B & 62.0 & 69.5 & 64.3 \\

    \midrule
    \rowcolor{gray!20}
    \multicolumn{4}{c}{\it{Retain 192 Tokens \textcolor{green!60!black}{($\downarrow$ 66.7\%)}}}\\
    FastV {\scriptsize\ensuremath{(\mathrm{ECCV24})}} & 52.6 & 52.5 & 61.0 \\
    SparseVLM {\scriptsize\ensuremath{(\mathrm{ICML25})}} & 59.6 & 68.7 & 62.5 \\
    VisPruner {\scriptsize\ensuremath{(\mathrm{ICCV25})}} & 60.3 & 68.3 & 62.0 \\
    CDPruner {\scriptsize\ensuremath{(\mathrm{NeurIPS25})}} & 60.8 & 68.9 & 62.5 \\
    DivPrune {\scriptsize\ensuremath{(\mathrm{CVPR25})}} & 60.0 & 68.7 & 61.8 \\
    PriorTR {\scriptsize\ensuremath{(\mathrm{ECCV26})}} & 60.4 & 68.6 & 63.5 \\
    \rowcolor{blue!8}
    \textbf{SHARP} (Ours) & 60.5 & 68.6 & 62.7 \\

    \midrule
    \rowcolor{gray!20}
    \multicolumn{4}{c}{\it{Retain 128 Tokens \textcolor{green!60!black}{($\downarrow$ 77.8\%)}}}\\
    FastV {\scriptsize\ensuremath{(\mathrm{ECCV24})}} & 49.6 & 60.2 & 56.1 \\
    SparseVLM {\scriptsize\ensuremath{(\mathrm{ICML25})}} & 56.0 & 67.1 & 60.0 \\
    VisPruner {\scriptsize\ensuremath{(\mathrm{ICCV25})}} & 57.9 & 68.8 & 60.9 \\
    CDPruner {\scriptsize\ensuremath{(\mathrm{NeurIPS25})}} & 59.6 & 68.9 & 62.4 \\
    DivPrune {\scriptsize\ensuremath{(\mathrm{CVPR25})}} & 59.3 & 68.4 & 60.9 \\
    PriorTR {\scriptsize\ensuremath{(\mathrm{ECCV26})}} & 59.1 & 68.6 & 62.8 \\
    \rowcolor{blue!8}
    \textbf{SHARP} (Ours) & 60.1 & 68.8 & 62.1 \\

    \midrule
    \rowcolor{gray!20}
    \multicolumn{4}{c}{\it{Retain 64 Tokens \textcolor{green!60!black}{($\downarrow$ 88.9\%)}}}\\
    FastV {\scriptsize\ensuremath{(\mathrm{ECCV24})}} & 46.1 & 51.1 & 47.2 \\
    SparseVLM {\scriptsize\ensuremath{(\mathrm{ICML25})}} & 52.7 & 62.2 & 56.2 \\
    VisPruner {\scriptsize\ensuremath{(\mathrm{ICCV25})}} & 55.8 & 68.8 & 59.6 \\
    CDPruner {\scriptsize\ensuremath{(\mathrm{NeurIPS25})}} & 58.8 & 68.1 & 60.4 \\
    DivPrune {\scriptsize\ensuremath{(\mathrm{CVPR25})}} & 57.8 & 68.4 & 59.0 \\
    PriorTR {\scriptsize\ensuremath{(\mathrm{ECCV26})}} & 56.0 & 68.8 & 62.5 \\
    \rowcolor{blue!8}
    \textbf{SHARP} (Ours) & 57.8 & 68.9 & 60.2 \\
  \bottomrule
\end{tabularx}
\caption{General vision-language performance for LLaVA-1.5-7B across token budgets. SHARP remains competitive under aggressive pruning.}
\label{table3:general}
\end{table}

\begin{table}[t]
\centering
\small
\setlength{\tabcolsep}{3pt}
\begin{tabular}{l|ccccc}
  \toprule
    \multirow{2}{*}{\textbf{Method}} & \multicolumn{2}{c}{\textbf{CHAIR}} & \multirow{2}{*}{\textbf{Recall $\uparrow$}} & \multicolumn{2}{c}{\textbf{Per caption}} \\
    \cmidrule(lr){2-3} \cmidrule(lr){5-6}
     & $\bm{s\downarrow}$ & $\bm{i\downarrow}$ & & \textbf{Objs.} & \textbf{Words} \\
    \midrule
    \rowcolor{gray!20}\multicolumn{6}{c}{\it{LLaVA-NeXT-7B ~—~ Retain 320 Tokens}}\\
    Full model {\scriptsize\textcolor{gray}{(100\%)}} & 29.0 & 8.9 & 65.1 & 6.7 & 160.2 \\
    Relevance-only & 33.8 & 9.0 & 63.5 & 6.8 & 153.9 \\
    CDPruner {\scriptsize\ensuremath{(\mathrm{NeurIPS25})}} & 30.2 & 8.8 & 63.8 & 6.8 & 153.9 \\
    Saliency-only & 27.0 & 6.6 & 61.9 & 6.5 & 145.3 \\
    VisPruner {\scriptsize\ensuremath{(\mathrm{ICCV25})}} & 28.4 & 7.6 & 62.9 & 6.5 & 143.1 \\
    \rowcolor{blue!8}\textbf{SHARP} (Ours) & 27.2 & 7.6 & 62.8 & 6.1 & 146.6 \\
    \midrule
    \rowcolor{gray!20}\multicolumn{6}{c}{\it{Qwen3-VL-8B ~—~ Retain 64 Tokens}}\\
    Full model {\scriptsize\textcolor{gray}{(100\%)}} & 53.4 & 10.7 & 75.1 & 10.8 & 317.8 \\
    Relevance-only & 49.8 & 10.6 & 69.1 & 10.0 & 272.3 \\
    CDPruner {\scriptsize\ensuremath{(\mathrm{NeurIPS25})}} & 46.2 & 10.1 & 69.1 & 9.6 & 272.6 \\
    Saliency-only & 46.8 & 10.2 & 69.1 & 9.5 & 271.6 \\
    VisPruner {\scriptsize\ensuremath{(\mathrm{ICCV25})}} & 47.0 & 10.0 & 69.0 & 9.3 & 269.7 \\
    \rowcolor{blue!8}\textbf{SHARP} (Ours) & 45.2 & 10.1 & 68.4 & 9.2 & 272.7 \\
  \bottomrule
\end{tabular}
\caption{CHAIR results for LLaVA-NeXT-7B and Qwen3-VL-8B under aggressive pruning. SHARP
lowers CHAIR metrics relative to Relevance-only on both backbones.}
\label{table:crossbackbone_chair}
\end{table}

\paragraph{Benchmarks and Metrics.}
Our primary benchmark is POPE-adversarial~\cite{li2023evaluating}, whose negative questions target absent objects that frequently co-occur with present ones, making it diagnostic of self-confirming false positives. We report FP (hallucination) and FN (omission) separately, together with accuracy, F1, and the Yes ratio.
HallusionBench~\cite{guan2024hallusionbench} extends this evaluation beyond object existence to paired questions requiring broader visual reasoning. We apply the same FP/FN decomposition, scoring yes/no answers with the POPE parsing rule, and report all-sample, question-pair, and figure-level accuracies (aAcc, qAcc, and fAcc). For open-ended captioning, CHAIR~\cite{rohrbach2018object} reports sentence- and instance-level hallucination ($\mathrm{CHAIR}{s}$ and $\mathrm{CHAIR}{i}$), alongside object recall and caption statistics. General capability is evaluated on GQA~\cite{hudson2019gqa}, ScienceQA~\cite{lu2022learn}, and MMBench~\cite{liu2024mmbench}.

\paragraph{Implementation Details.}
SHARP is training-free and prunes once before the first LLM layer. Relevance is computed in CLIP space before projection, and saliency from mean CLS-to-patch attention over the final four vision layers. Experiments use greedy decoding on an NVIDIA A100 80GB GPU. 
For Qwen3-VL, relevance is computed with an external CLIP model (Supp.~A), at the cost of an additional CLIP forward pass.
We tune $(\alpha,\beta)=(0.25,0.5)$ once on POPE-random and POPE-popular, reserve POPE-adversarial for evaluation, and fix them elsewhere (Supp.~E).

\subsection{Results}

\begin{table}[t]
\centering
\small
\setlength{\tabcolsep}{2.5pt}
\begin{tabular}{l|ccccc}
  \toprule
    \textbf{Method} & \textbf{F1 $\uparrow$} & \textbf{Acc $\uparrow$} & \textbf{FP $\downarrow$} & \textbf{FN $\downarrow$} & \textbf{Yes(\%)} \\
    \midrule
    \rowcolor{blue!8}
    \textbf{SHARP} (Full method)      & 85.0 & 85.4 & 180 & 258 & 47.4 \\
    
    \quad w/o feature attenuation    & 84.7 & 84.9 & 202 & 250 & 48.4 \\
    \quad w/o context restoration            & 84.6 & 84.7 & 215 & 243 & 49.1 \\
    \quad w/o both    & 84.2 & 84.2 & 232 & 241 & 49.7 \\

    \arrayrulecolor{gray!35}
    \midrule
    \arrayrulecolor{black}
    \quad w/ fixed quota ($C\!\equiv\!0.84$) & 84.6 & 84.9 & 193 & 259 & 47.8 \\
  \bottomrule
\end{tabular}
\caption{Component ablation for LLaVA-1.5-7B on POPE-adversarial at 64 tokens. Removing either component increases FP, masked in F1 by opposing FN changes. The last row replaces the adaptive quotas with fixed ones.}
\label{table:ablation}
\end{table}

\paragraph{Hallucination in Closed-ended QA (POPE and HallusionBench).}
Across token budgets, relevance-driven methods remain more hallucination-prone and less omission-prone than saliency-driven methods (Table~\ref{table1:main}). At every budget, SHARP yields fewer FP than both Relevance-only and CDPruner while improving F1 and accuracy over Relevance-only; the gap is largest at the most aggressive 64-token budget ($232$ and $217\!\rightarrow\!180$; McNemar's test, $p<10^{-9}$ and $p<10^{-5}$). Although FN increase modestly ($241\!\rightarrow\!258$), they remain below the full-token model's $313$, and total errors decrease ($473\!\rightarrow\!438$), showing that the FP reduction is not offset by an equivalent rise in FN.

On HallusionBench (Table~\ref{table3:hallusion}), the opposing profiles appear beyond object existence: relevance-driven methods produce more FP, with CDPruner producing the most FP despite its added diversity, while saliency-driven methods shift errors toward FN. Compared with Relevance-only, only SHARP lowers FP without increasing FN; methods with lower FP than SHARP all have higher FN, at aAcc within $0.2$ points of SHARP's. Consistency metrics degrade more: under Relevance-only, qAcc and fAcc drop ($16.7\!\rightarrow\!12.1$ and $22.8\!\rightarrow\!18.5$), and SHARP recovers most of both losses ($15.8$ and $22.5$). SHARP's FP reduction is smaller than on POPE but in the same direction.

\paragraph{Caption Hallucination (CHAIR).}
The hallucination--omission trade-off also appears in open-ended captioning. Table~\ref{table2:chair} shows that lower CHAIR scores often coincide with lower recall and shorter captions, so CHAIR alone cannot distinguish improved grounding from conservative generation. PriorTR exemplifies this ambiguity, achieving the lowest CHAIR scores with the shortest captions and lowest recall among the published methods, and its advantage narrows substantially under length matching (see Analysis).
CDPruner, despite its instruction-conditioned diversity, records the highest $\mathrm{CHAIR}{s}$ of all methods.
SHARP instead lowers both CHAIR metrics relative to Relevance-only while improving recall, and outperforms VisPruner on both metrics at nearly matched recall, despite longer captions.
SHARP therefore improves the hallucination--omission operating point, not merely through conservative generation.

\begin{figure}[t]
    \centering
    \includegraphics[width=0.95\linewidth]{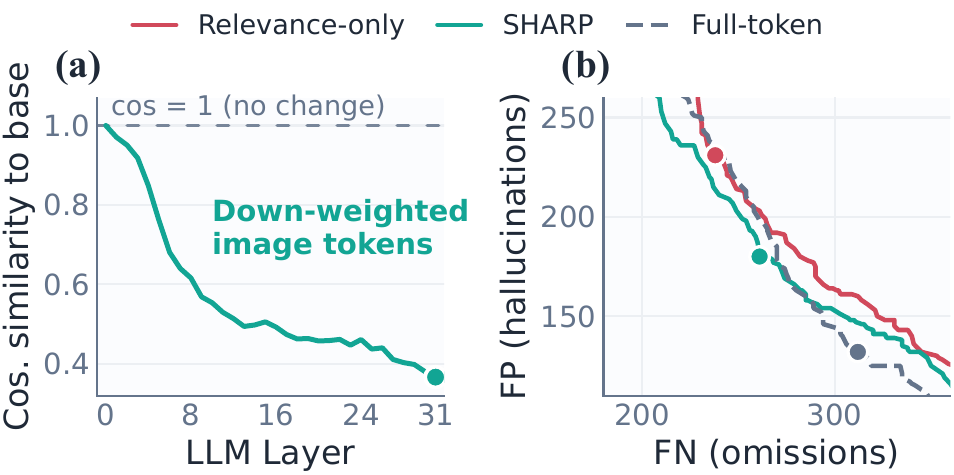}
    \caption{How SHARP acts on LLaVA-1.5-7B. (a) Hidden states of the down-weighted tokens diverge across layers with and without attenuation. (b) FP--FN curves traced by a Yes-logit bias; SHARP's lies below Relevance-only's.}
    \label{figure:add}
\end{figure}

\paragraph{Backbone Generalization.}
The criterion-specific pattern persists on both additional backbones (Table~\ref{table:crossbackbone_chair}): Relevance-only yields higher $\mathrm{CHAIR}{s}$ than Saliency-only, exceeding the full model on LLaVA-NeXT. Since all Qwen3-VL pruners shorten captions similarly, only pruner-to-pruner comparisons are length-matched; Relevance-only is the most hallucination-prone and SHARP the least ($49.8$ vs.\ $45.2$). 
Across backbones, SHARP lowers both CHAIR metrics relative to Relevance-only, with fewer objects per caption ($6.8\!\rightarrow\!6.1$ on LLaVA-NeXT, $10.0\!\rightarrow\!9.2$ on Qwen3-VL) and a recall decrease of only $0.7$ percentage points on each backbone, so the CHAIR gains come at little cost to coverage of present objects. 
The concentration--FP association also appears on LLaVA-NeXT-7B: Relevance-only's excess FP rate over the full model on absent-object questions is $0.2$ percentage points in the bottom 70\% of $C_{\mathrm{full}}$ versus $5.3$ in the top 30\% ($p<0.01$). Qwen3-VL-8B shows the same directional trend ($0.7$ vs.\ $2.9$ percentage points; Supp.~K).
SHARP also remains competitive at 34B (Supp.~F).

\paragraph{General Vision-Language Capability.}
Across budgets, SHARP remains within one point of the strongest baseline on GQA and ScienceQA, and remains competitive on MMBench (Table~\ref{table3:general}); its hallucination gains do not come at the cost of vision-language capability.

\section{Analysis}

\begin{table}[t]\centering\small
\setlength{\tabcolsep}{3pt}
\begin{tabular}{l|cc|cc}
    \toprule
     & \multicolumn{2}{c|}{$\bm{\mathrm{CHAIR}{s}\downarrow}$} & \multicolumn{2}{c}{$\bm{\mathrm{CHAIR}{i}\downarrow}$} \\
    Word budget & SHARP & PriorTR & SHARP & PriorTR \\
    \midrule
    No truncation & 49.8 & 39.6 & 15.5 & 13.2 \\
    60 words & 33.2 & 29.0 & 10.6 & 10.1 \\
    40 words & 18.6 & 17.2 & 7.3 & 7.5 \\
    \bottomrule
\end{tabular}
\caption{Length-controlled CHAIR evaluation for SHARP vs.\ PriorTR (LLaVA-1.5-7B, 64 tokens). Applying the same word budget substantially narrows both gaps.}
\label{tab:length}
\end{table}

\begin{table}[t]
\centering
\small
\setlength{\tabcolsep}{4pt}
\begin{tabular}{l|cccc}
    \toprule
    \multirow{2}{*}{Method} & FLOPs & Latency & GPU Mem. & \multirow{2}{*}{F1} \\
     & (T) & (ms) & (GB) & \\
    \midrule
    \rowcolor{gray!20}\multicolumn{5}{c}{\it{Full Model, All 576 Tokens}}\\
    LLaVA-1.5-7B & 8.47 & 136.0 & 16.45 & 84.2 \\
    \midrule
    \rowcolor{gray!20}
    \multicolumn{5}{c}{\it{Retain 64 Tokens}} \\
    VisPruner {\scriptsize\ensuremath{(\mathrm{ICCV25})}}   & 1.64 & 89.0 & 16.25 & 78.9 \\
    CDPruner {\scriptsize\ensuremath{(\mathrm{NeurIPS25})}} & 1.64 & 96.4 & 16.25 & 84.5 \\
    DivPrune {\scriptsize\ensuremath{(\mathrm{CVPR25})}}    & 1.64 & 90.1 & 16.25 & 83.1 \\
    \rowcolor{blue!8}SHARP (Ours)   & 1.64 & \textbf{86.5} & 16.25 & \textbf{85.0} \\
    \bottomrule
\end{tabular}
\caption{Efficiency on LLaVA-1.5-7B at 64 tokens, averaged over 100 POPE samples. Among
the compared pruners, SHARP is the fastest with the highest F1.}
\label{table:efficiency}
\end{table}

\paragraph{Component Ablation.}
We ablate SHARP's two components (Table~\ref{table:ablation}). Removing both raises FP by $52$, recovering the Relevance-only profile, while FN moves in the opposite direction ($258\!\rightarrow\!241$), explaining why F1 remains nearly unchanged as errors shift. 
Context restoration contributes more, but neither component alone achieves the full method's FP reduction. Each component lowers total errors, alone or added to the other ($473$ to $458$ with attenuation, $452$ with restoration, and $438$ with both); in each comparison, the FP reduction exceeds the FN increase. Fixing the quotas at the mean ($C\!\equiv\!0.84$) instead raises FP while barely changing FN and worsens caption hallucination ($\mathrm{CHAIR}{s}\; 49.8\!\rightarrow\!53.4$), so adaptivity contributes beyond the average intervention strength. A tuned fixed quota ($C\equiv0.7$) still yields $196$ FP at matched FN, compared with SHARP's $180$. Removing either component also reduces AUC ($0.921$ without restoration and $0.922$ without attenuation, vs.\ $0.924$ for SHARP; each $p<0.01$; Supp.~E, H).

\paragraph{Propagation of Feature Attenuation.}
Attenuation is not absorbed by early layers: hidden-state similarity with and without it falls to $0.37$ by the final layer (Figure~\ref{figure:add}(a)), and it lowers the final Yes--No logit margin on ground-truth ``No'' samples. A logit lens shows the attenuated token loses its query-consistent decoding only in later layers---graded weakening, not input-level erasure (Supp.~I).

\paragraph{Disentangling Grounding from the Operating Point.}
Since a Yes-logit bias alone traverses POPE's FP--FN balance, a lower FP count is not by itself evidence of better grounding. SHARP's curve lies below Relevance-only's (Figure~\ref{figure:add}(b)), with higher AUC ($0.924$ vs.\ $0.917$; DeLong test~\cite{delong1988comparing}, $p<10^{-4}$) approaching the full-token model's ($0.926$). Re-thresholded to SHARP's operating point, Relevance-only remains worse ($203$ vs.\ $180$ FP at matched FN; Supp.~H)---so its F1 parity with the full-token model hides two degradations: a lower frontier and a shifted point on it.
The choice of attenuated tokens also matters: attenuating the same number of randomly selected retained tokens by the same factor yields $191$--$197$ FP at matched FN across five draws, compared with SHARP's $180$.

\paragraph{Disentangling Grounding from Caption Length.}
Two controls, acting in opposite directions, separate grounding from conservative generation. First, truncating both methods to a word budget sharply narrows the $\mathrm{CHAIR}{s}$ gap, with $\mathrm{CHAIR}{i}$ reversing at the tightest budget (Table~\ref{tab:length}). Second, forcing PriorTR to generate $\geq 120$ tokens raises $\mathrm{CHAIR}{s}$ ($39.6\!\rightarrow\!43.4$) while barely changing recall ($69.1\!\rightarrow\!69.4$), so its low recall is not early termination. Both controls therefore trace PriorTR's advantage to its shorter outputs; truncation alone could favor SHARP's longer outputs, but lengthening PriorTR agrees. The residual $\mathrm{CHAIR}{s}$ gap coincides with its lower recall (Table~\ref{table2:chair}): length is matched, coverage is not.

\paragraph{Efficiency.}
Table~\ref{table:efficiency} reports end-to-end efficiency in FP16, including visual encoding, token selection, LLM prefill, and decoding. 
Because all pruners retain $64$ tokens, latency differences primarily reflect selection overhead. SHARP is the fastest while achieving the highest F1 ($85.0$), and cuts latency from the full model's $136.0$ ms. Unlike many generation-side hallucination mitigations, it requires neither an additional decoding pass nor repeated LLM evaluation.

\paragraph{Scope and Limitations.}
On Qwen3-VL, relevance is computed with an external CLIP model, adding one CLIP forward pass at inference. When the frame offers little context, restored tokens may not supply disconfirming evidence (Supp.~J). Our analysis centers on object existence and captioning; extending the hallucination--omission decomposition to relation and attribute hallucinations, as well as multi-turn and long-context settings, remains future work.

\section{Conclusion}
We identify \emph{self-confirmation}, a failure mode in which relevance pruning retains query-aligned cues while discarding the context needed to verify the premise, turning grounded negative answers into false-positive hallucinations. This input-side failure persists under controls for redundancy, a general affirmative bias, and token scarcity, yet aggregate metrics obscure it by collapsing hallucination and omission into a single score. SHARP supports this account by adaptively restoring context and attenuating dominant query evidence, reducing hallucination without merely increasing omission. As pruning methods approach full-token F1, their hallucination--omission balance becomes increasingly important for interpreting that performance. Visual token pruning should therefore report hallucination and omission separately and enable application-dependent trade-off control.

\section*{Acknowledgments}
This work was supported by the Institute of Information and Communications Technology Planning and Evaluation (IITP) grant funded by the Korean government (MSIT) (No. RS-2025-02263031, Development of On-Device AI Cooperative Actions (Perception, Decision-Making, and Response) Among Networked Devices).

\bibliography{aaai2027}




\input{supple_arxiv.tex}
\end{document}

%% file: supple_arxiv.tex
\definecolor{attrow}{gray}{0.93}
\renewcommand{\thefigure}{S\arabic{figure}}
\renewcommand{\thetable}{S\arabic{table}}
\renewcommand{\theequation}{S\arabic{equation}}
\setcounter{figure}{0}
\setcounter{table}{0}
\setcounter{equation}{0}
\twocolumn[{\centering\LARGE\bfseries Supplementary Material\par\vspace{3.0em}}]


\appendix
\setcounter{section}{0}
\setcounter{secnumdepth}{2}
\renewcommand{\thesection}{\Alph{section}}

\begin{algorithm}[tb]
\caption{SHARP}
\label{alg:sharp}
{\raggedright
\textbf{Input}: visual tokens $\{v_i\}_{i=1}^{N}$, relevance scores
$\{r_i\}_{i=1}^{N}$, saliency scores $\{a_i\}_{i=1}^{N}$, token budget $T$\par
\textbf{Parameters}: context-restoration coefficient $\alpha$ and attenuation coefficient $\beta$\par
}
\begin{algorithmic}[1]
\STATE Select the top-$T$ tokens by relevance as $E_0$.
\STATE Compute $C=C_{\mathrm{sel}}$ using Eq.~(3).
\STATE Set $n_s=\lfloor\alpha TC\rceil$ and $n_h=\lfloor\beta TC\rceil$.
\STATE Let $E$ be $E_0$ without its $n_s$ least-relevant tokens.
\FOR{each token $i\notin E_0$}
    \STATE Compute $g_i=a_i\left(1-\max_{j\in E}\cos(v_i,v_j)\right)$.
\ENDFOR
\STATE Let $\hat{E}$ be $E$ with the $n_s$ highest-scoring candidates added.
\STATE Initialize $\widetilde{v}_i\leftarrow v_i$ for all $i\in\hat{E}$
\FOR{each of the top-$n_h$ tokens in $E$ by relevance}
    \STATE $\widetilde{v}_i \leftarrow (1-\beta C)v_i$.
\ENDFOR
\STATE \textbf{return} $\{\tilde{v}_i\}_{i\in\hat{E}}$.
\end{algorithmic}
\end{algorithm}

\section{Implementation Details}
Algorithm~\ref{alg:sharp} summarizes SHARP at inference time; this section specifies the settings under which it is run.

\paragraph{Model and inference settings.}
We use the official checkpoints of \texttt{liuhaotian/llava-v1.5-7b}~\cite{liu2024improved}, \texttt{liuhaotian/llava-v1.6-vicuna-7b} and \texttt{liuhaotian/llava-v1.6-34b}~\cite{liu2024llavanext}, and \texttt{Qwen/Qwen3-VL-8B-Instruct}~\cite{bai2025qwen3}, all in FP16 with greedy decoding. Because decoding and token selection involve no stochastic sampling, we report one run per configuration. SHARP is training-free and adds no learnable parameters. Visual tokens are selected once, before the first language-model layer, and remain fixed throughout generation. Query-relevance scores are defined below; visual saliency scores $a_i$ average the CLS-to-patch attention over the final four vision-encoder layers. The temperature in Eq.~(1) is fixed to $\tau\!=\!0.05$ unless otherwise specified.

\paragraph{Query relevance.}
Let $\mathbf{u}_i$ be the CLIP embedding~\cite{radford2021learning} of visual token $i$, obtained by applying CLIP's visual projection to the patch feature that the multimodal projector receives. Let $\mathbf{q}$ be the CLIP text embedding of the question, from the EOS position of the text encoder. With $\hat{x}=x/\lVert x\rVert$, we score each token by its negated cosine similarity in CLIP's joint image--text space, min-max normalized over the $N$ tokens:
\begin{equation}
r_i=\operatorname{minmax}_i\!\left(-\hat{u}_i^{\top}\hat{q}\right).
\end{equation}
The negation is intentional: raw CLIP patch--text similarity tends to peak on background rather than on the queried region~\cite{li2025closer}, so its negation serves as the query-aligned cue. All reported results, including Figure~S2, use this score. Within $E_0$, scores are min-max normalized again before Eq.~(3). For SHARP, padding patches introduced by LLaVA's square padding are excluded from ranking; applying the same mask to Relevance-only changes its FP/FN only marginally ($232/241\!\rightarrow\!230/248$).
Relevance is therefore computed entirely in CLIP's joint image-text space, before the multimodal projector and without any language-model forward pass. Scores enter SHARP only through the softmax of Eq.~(1) and through their ranking.
\texttt{Qwen3-VL} does not use a CLIP vision encoder, so we score its visual tokens with a separate CLIP model (\texttt{CLIP ViT-L/14-336}): the CLIP relevance map is bilinearly resampled to Qwen3-VL's merged token grid. The two preprocessors handle aspect ratio differently---CLIP crops to a square, Qwen3-VL preserves the original ratio at variable resolution---so this spatial alignment is approximate, increasingly so for non-square inputs.

\paragraph{Hardware and software.}
All experiments are conducted on a single NVIDIA A100 GPU with 80\,GB of memory, hosted on a dual AMD EPYC 7763 64-core machine running Ubuntu 22.04.5 LTS. We use Python $3.10$, PyTorch $2.1.2$, Transformers $4.37.2$ (5.0.1.dev0 for Qwen3-VL-8B, whose model class requires it), CUDA $12.1$, and no FlashAttention. End-to-end latency includes image preprocessing, vision encoding, token scoring and selection, language-model prefill, and autoregressive decoding. Efficiency measurements are averaged over 100 POPE~\cite{li2023evaluating} samples after 3 warm-up iterations. GPU memory is the peak allocated memory; the CLIP text encoder is loaded for every method, so memory differs little across pruners.

\paragraph{Evaluation protocols.} For HallusionBench, we score the 951 questions that include an image, parsing answers with the same Yes/No rule as POPE. MMBench is evaluated with CircularEval on the dev split: a question counts as correct only if all of its circular option permutations are answered correctly.

\section{Controlled Smoothing of Relevance Concentration}

\begin{table}[t]
\centering
    \begin{tabular}{@{}l|ccccc@{}}
    \toprule
    $\sigma$ & $C_{\mathrm{full}}$ & \textbf{FP $\downarrow$} & \textbf{FN $\downarrow$} & \textbf{Recall $\uparrow$} & \textbf{Yes ratio(\%)} \\
    \midrule
    0.0 & 0.622 & 232 & 241 & 0.839 & 49.7 \\
    0.5 & 0.486 & 215 & 254 & 0.831 & 48.7 \\
    1.0 & 0.283 & 190 & 285 & 0.810 & 46.8 \\
    2.0 & 0.180 & 156 & 345 & 0.770 & 43.7 \\
    3.0 & 0.149 & 132 & 439 & 0.707 & 39.8 \\
    \bottomrule
    \end{tabular}
    \caption{Controlled smoothing of the query-relevance map. Increasing the Gaussian width $\sigma$ lowers pre-selection relevance concentration and monotonically reduces false positives, but progressively increases false negatives and lowers recall, revealing a hallucination--omission trade-off.}
\label{tab:sigma}
\end{table}

Observation~1 shows that false-positive hallucination rises with relevance concentration across samples. Because this comparison is made across different images, however, concentration may be confounded with other factors that make a sample difficult. We therefore hold the image and question fixed and intervene on the relevance distribution.

\paragraph{Setup.}
Before token selection, we convolve the $24\times24$ relevance map with an isotropic Gaussian of standard deviation $\sigma$ (in patch units). Increasing $\sigma$ spreads locally concentrated relevance mass over neighboring patches while leaving the token budget unchanged. We then apply pure relevance-based top-$64$ selection. We report $C_{\mathrm{full}}$ measured on the smoothed map together with the error profile over POPE-adversarial.

\paragraph{Results.}
Table~\ref{tab:sigma} gives the full results behind Figure~2(b) of the main paper. Smoothing reduces relevance concentration from $0.622$ to $0.149$, while false positives decrease monotonically from $232$ to $132$. Across intervention strengths, lower concentration is therefore consistently accompanied by fewer false-positive hallucinations on the same set of image--question pairs. This provides a within-sample counterpart to the cross-sample association in Observation~1.

The cost is equally clear. False negatives increase from $241$ to $439$, recall falls from $0.839$ to $0.707$, and the Yes ratio decreases from $49.7\%$ to $39.8\%$. At $\sigma=0.5$, the false-positive reduction roughly offsets the false-negative increase, leaving total errors nearly unchanged ($473\!\rightarrow\!469$); stronger smoothing then raises them, shifting the model toward omission.

Two conclusions follow. First, false positives fall monotonically as concentration is lowered on the same image--question pairs, complementing the cross-sample association in Observation~1. Because smoothing also changes which tokens are retained and raises false negatives, it does not by itself isolate the mechanism. Sections~G and~H provide complementary analyses of criterion-dependent error patterns and threshold-controlled performance. Second, flattening the relevance map is insufficient as a standalone remedy: beyond $\sigma=1.0$ its false negatives ($345$ and $439$) exceed the full-token model's $313$, forfeiting the evidence that pruning is meant to preserve. Concentration is therefore best treated as a risk signal rather than a quantity to minimize. SHARP acts on this reading: instead of diffusing relevance, it substitutes complementary salient context for the low-ranked tail and attenuates, rather than removes, dominant query-aligned tokens, reaching $180$ false positives at $258$ false negatives---still below the full-token model's $313$ (Table~2).

\section{False-Positive Rate across Concentration Deciles}

Observation~1 and the controlled-smoothing analysis identify relevance concentration as an indicator of hallucination risk using $C_{\mathrm{full}}$, measured over all pre-selection tokens. SHARP, however, adapts its intervention to $C_{\mathrm{sel}}$, the concentration \emph{within} the relevance-selected set $E_0$ (Eq.~(3)). This is the natural scale for the method: $E_0$ is the evidence actually retained under relevance pruning, and both quotas $n_s$ and $n_h$ act on it. We therefore check whether $C_{\mathrm{sel}}$ tracks hallucination as well.

\paragraph{Setup.}
For each of the $1{,}500$ POPE-adversarial absent-object questions, we compute $C_{\mathrm{sel}}$ on the top-$64$ relevance-selected tokens (mean $C_{\mathrm{sel}}\!=\!0.84$), sort the questions by $C_{\mathrm{sel}}$ into ten equal-sized bins of $150$, and report the relevance-only false-positive rate in each bin.

\begin{figure}[t]
  \centering
  \includegraphics[width=\linewidth]{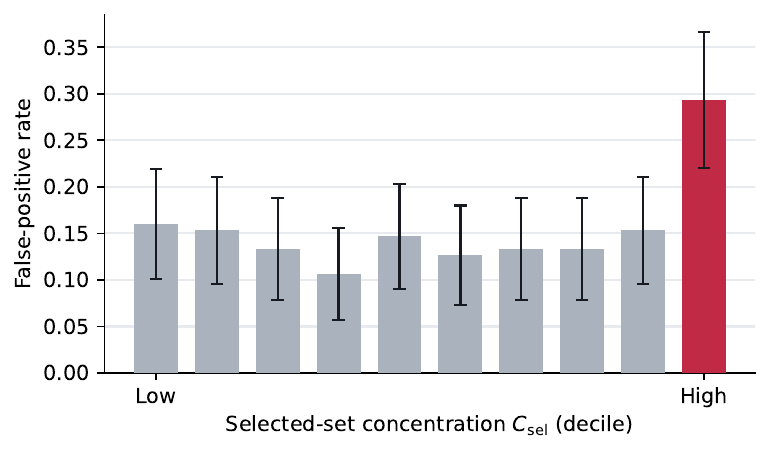}
  \caption{Relevance-only false-positive rate by selected-set concentration ($C_{\mathrm{sel}}$) decile on the $1{,}500$ POPE-adversarial absent-object questions (64-token budget, $150$ per decile). Error bars show 95\% CIs.}
  \label{fig:csel_fp}
\end{figure}

\paragraph{Results.}
As shown in Figure~\ref{fig:csel_fp}, the false-positive rate remains near $0.13$ across the lower nine deciles and rises sharply to $0.29$ in the most concentrated decile---mirroring the $C_{\mathrm{full}}$ pattern in Figure~2(a). The signal is compressed, however, spanning $0.13$ to $0.29$ against $0.09$ to $0.48$ for $C_{\mathrm{full}}$: because top-$T$ selection sharpens the retained distribution, most samples already have high $C_{\mathrm{sel}}$ (mean $0.84$ vs.\ $0.62$ for $C_{\mathrm{full}}$), leaving a narrower dynamic range across bins. Nevertheless, the selected sets most prone to
self-confirmation remain identifiable at the top of the $C_{\mathrm{sel}}$ range, precisely where SHARP intervenes most aggressively. $C_{\mathrm{full}}$ therefore diagnoses the phenomenon, while $C_{\mathrm{sel}}$ calibrates the intervention strength within $E_0$.

\paragraph{Full-token control.}
Concentration may also track intrinsically hard negatives, so we repeat the $C_{\mathrm{full}}$ decile analysis for the full-token model. Its false-positive rate also rises with concentration ($4.0\%\!\rightarrow\!29.3\%$ from the lowest to the highest decile), showing that part of the trend in Figure~2(a) is shared with the unpruned model. At the default operating points, however, Relevance-only exceeds the full-token model in every decile: the excess rises from $5.3$ percentage points in the lowest decile to $19.3$ in the highest, where SHARP reduces it to $9.3$. The paired Yes--No margin difference between Relevance-only and Saliency-only also increases with $C_{\mathrm{full}}$ (Spearman $\rho=0.18$, $p<10^{-6}$; $\rho=0.11$ on LLaVA-NeXT-7B, Section~\ref{sec:backbones}), indicating concentration-dependent differences between the selection criteria that are not captured by a constant shift in the Yes--No margin. The excess FP also persists under RePOPE relabeling (Section~G).

\section{Validating CLIP Relevance as a Rank Proxy for LLM Attention}

\begin{figure}[t]
    \centering
    \includegraphics[width=\linewidth]{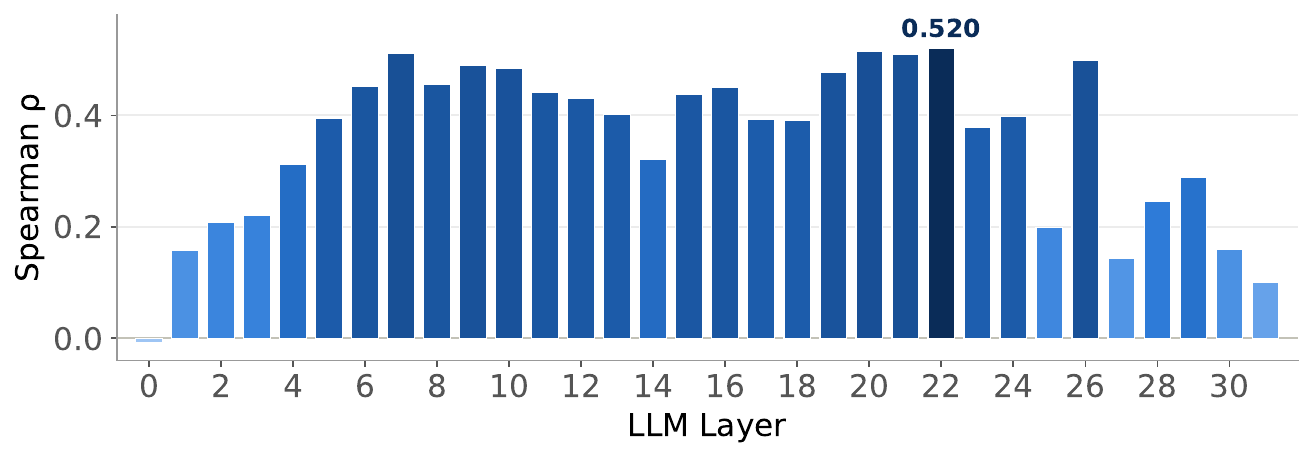}
    \caption{Layer-wise Spearman rank correlation between CLIP-based query-relevance scores and query-to-image attention in LLaVA-1.5-7B, averaged over 3{,}000 image--question pairs. It is highest in the intermediate layers, peaking at $0.520$ at layer 22. Layer indices are zero-based.}
    \label{figure_s2:clip_proxy}
\end{figure}

SHARP computes query relevance in CLIP's joint image--text space (Eq.~(S1)), rather than extracting query-to-image attention from the language model. We therefore examine whether the resulting relevance scores reflect which visual tokens the language model subsequently emphasizes. The goal is not to reproduce the exact attention magnitudes, but to test whether CLIP relevance provides a rank-aligned proxy for query-conditioned visual attention.

\paragraph{Setup.}
For each image--question pair, we compute $r_i$ (Eq.~(S1)) for each of the 576 visual tokens. We then forward the same, unpruned input through LLaVA-1.5-7B with eager attention and extract the query-to-image attention over those tokens at each of its 32 layers. Queries are the question tokens that follow the image block; attention is averaged over heads and query positions. For layer $\ell$, we measure the Spearman rank correlation between the two signals:
\begin{equation}
    \rho^{(\ell)}
    =\operatorname{Spearman} \left(\{r_i\}_{i=1}^{576}, \{a_i^{(\ell)}\}_{i=1}^{576}\right),
\end{equation}
where $a_i^{(\ell)}$ denotes the attention to visual token $i$ at layer $\ell$. We repeat this procedure over the 3{,}000 POPE-adversarial image--question pairs and report the per-layer average.

\paragraph{Results.}
Figure~\ref{figure_s2:clip_proxy} reports the layer-wise correlation. The two signals are positively rank-correlated in every language-model layer but the first, where the correspondence is near zero. The correlation rises across the early layers, is highest through the middle of the network---peaking at $0.520$ at layer 22---and is lowest in the final layers. Layer-to-layer variation around this shape is substantial; layer 26 is a conspicuous exception to the late decline. We therefore read the figure as evidence for an aggregate tendency rather than for the behavior of any individual layer. That tendency is consistent with alignment strengthening after the initial multimodal processing stages and weakening again toward answer generation.

SHARP uses relevance to order visual tokens and to measure their concentration, not to predict how strongly the language model will attend to them. The correlations support exactly that use: a ranking available in the vision encoder already tracks, in aggregate, the ranking induced later by the language model. SHARP can therefore act on dominant visual evidence before the language model runs, with no forward pass needed to read its attention.

\paragraph{Robustness to proxy quality.}
To assess whether SHARP remains effective when CLIP--LLM alignment is weak, we divide the 3,000 image--question pairs into thirds by their per-sample rank correlation at layer 22, where the average correlation peaks. From the lowest- to the highest-agreement third, Relevance-only adds $44$/$30$/$25$ false positives over the full-token model, while SHARP reduces these counts by $23$/$11$/$17$, respectively (in a SHARP rerun yielding $181$ FP overall), and keeps false negatives below the full-token model's in every third. Correlations averaged over layers 6--22 or over all layers yield the same qualitative pattern, with SHARP reducing false positives in every third. Thus, SHARP reduces false positives even where CLIP relevance is least aligned with the language model's attention.

An intervention complements this correlational evidence: attenuating the high-relevance tokens that this ranking selects drives their hidden states progressively away from the unattenuated run (Figure~4(a)) and lowers the Yes--No logit margin on grounded negatives, quantified in Section~I.

\section{Hyperparameter Selection and Sensitivity}

\begin{table}[t]
\centering\small
    \begin{tabular}{@{}l|ccccc@{}}
    \toprule
     & \textbf{FP$\downarrow$} & \textbf{FN$\downarrow$} & \textbf{Err$\downarrow$} & \textbf{Acc$\uparrow$} & \textbf{F1$\uparrow$} \\
    \midrule
    \rowcolor{attrow}
    \multicolumn{6}{@{}c@{}}{\emph{Context-restoration coefficient $\alpha$ ($\beta=0.5$)}}\\
    $0.00$          & 190 & 488 & 678 & 88.53 & 88.11 \\
    $0.10$          & 171 & 508 & 679 & 88.51 & 88.01 \\
    $\mathbf{0.25}$ & 155 & 518 & 673 & \textbf{88.61} & 88.06 \\
    $0.35$          & 159 & 528 & 687 & 88.38 & 87.80 \\
    $0.50$          & 153 & 534 & 687 & 88.38 & 87.77 \\
    $0.70$          & 144 & 558 & 702 & 88.12 & 87.43 \\
    \midrule
    \rowcolor{attrow}
    \multicolumn{6}{@{}c@{}}{\emph{Attenuation coefficient $\beta$ ($\alpha=0.25$)}}\\
    $0.00$          & 176 & 502 & 678 & 88.53 & 88.05 \\
    $0.20$          & 178 & 502 & 680 & 88.49 & 88.02 \\
    $0.35$          & 169 & 504 & 673 & \textbf{88.61} & 88.12 \\
    $\mathbf{0.50}$ & 155 & 518 & 673 & \textbf{88.61} & 88.06 \\
    $0.65$          & 142 & 546 & 688 & 88.36 & 87.71 \\
    $0.80$          & 141 & 572 & 713 & 87.94 & 87.20 \\
    \bottomrule
    \end{tabular}
    \caption{One-dimensional slices through the selected pair $(\alpha,\beta)=(0.25,0.5)$ on the combined POPE-random and POPE-popular splits ($n=5{,}910$) at a 64-token budget. Bold marks the selected value and the best accuracy in each block.}
    \label{tab:coefficient_selection}
\end{table}

\begin{figure}[t]
    \centering
    \includegraphics[width=\linewidth]{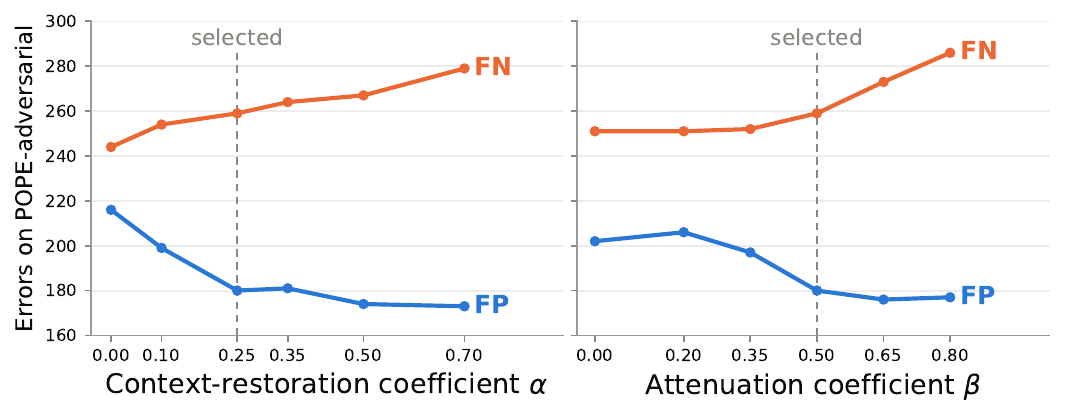}
    \caption{Sensitivity to $\alpha$ and $\beta$ on POPE-adversarial, after both were selected on the separate POPE-random/popular splits. Each panel varies one coefficient, holding the other at its selected value; dashed lines mark that configuration.}
    \label{fig:coefficient_sensitivity}
\end{figure}

\paragraph{Hyperparameter Selection.}

On the combined POPE-random and POPE-popular splits, we evaluate the full Cartesian product of $\alpha\in\{0,0.1,0.25,0.35,0.5,0.7\}$ and $\beta\in\{0,0.2,0.35,0.5,0.65,0.8\}$ under a 64-token budget. 
We select the pair with the highest accuracy, breaking ties by fewer false positives, and obtain $(\alpha,\beta)=(0.25,0.5)$. Table~\ref{tab:coefficient_selection} reports one-dimensional slices through this selected pair.



As shown in Table~\ref{tab:coefficient_selection}, $\alpha=0.25$ achieves the highest accuracy of $88.61$, with 155 false positives and 518 false negatives. Raising $\alpha$ further tends to reduce false positives but steadily adds false negatives, lowering accuracy. For $\beta$, both $0.35$ and $0.5$ reach the same best accuracy of $88.61$; we select $\beta=0.5$ because it yields fewer false positives ($155$ vs.\ $169$) at that accuracy. We therefore fix $(\alpha,\beta)=(0.25,0.5)$ for all subsequent POPE-adversarial evaluations.

\paragraph{Sensitivity on POPE-adversarial.}
Figure~\ref{fig:coefficient_sensitivity} shows one-dimensional sweeps on POPE-adversarial. Increasing $\alpha$ from $0$ to $0.25$ reduces false positives from $215$ to $180$, while false negatives increase from $243$ to $258$. Beyond $\alpha=0.25$ the reduction in false positives largely saturates, whereas false negatives continue to increase ($258\!\rightarrow\!279$ at $\alpha=0.7$). Similarly, increasing $\beta$ from $0$ to $0.5$ reduces false positives from $202$ to $180$ with a modest increase in false negatives ($250\!\rightarrow\!258$). Stronger attenuation yields little additional false-positive reduction but substantially increases false negatives, reaching $286$ at $\beta=0.8$.

Beyond the selected values, larger coefficients buy omission without further reducing hallucination. Accuracy varies by less than a point, so $(0.25,0.5)$ is not a narrow optimum; the coefficients move the error profile rather than the aggregate score,  allowing the error trade-off to be adjusted to application-specific costs. Because $\alpha$ sets how much of $E_0$'s tail is swapped for salient context, its sweep shifts the retained set from purely relevance-selected toward saliency-driven, and its FP/FN trajectory follows the same axis as the opposing profiles of Observation~2. A relevance core always survives, so the saliency-only extreme is never reached; total errors are lowest in the interior, not at either end.

\paragraph{Image-disjoint validation.} Because the POPE splits share all 500 images and 1,500 positive questions, we additionally perform image-disjoint five-fold cross-validation over the $3\times3$ neighborhood of the originally selected pair ($\alpha\in\{0.1,0.25,0.35\}$, $\beta\in\{0.35,0.5,0.65\}$): each fold tunes on the random and popular questions of four image folds and is evaluated on the adversarial questions of the held-out images. Aggregating predictions across the five held-out folds, selection by held-in accuracy yields $188$/$262$ FP/FN, while selection by AUC yields $182$/$272$, compared with $232$/$241$ for Relevance-only; every candidate in this neighborhood has fewer false positives than Relevance-only.

\paragraph{Softmax temperature.} Changing $\tau$ preserves the initial relevance ranking but changes $C$, thereby adjusting both quotas and the attenuation factor. SHARP yields $184$/$265$, $197$/$255$, and $218$/$253$ FP/FN at $\tau=0.02$, $0.1$, and $0.2$ ($180$/$258$ at $0.05$). Larger $\tau$ flattens the distribution and weakens the intervention, yet every setting keeps false positives below Relevance-only's $232$.

\paragraph{Tuned fixed control.} Table~7 fixes $C$ at its test-set mean ($0.84$). As a stronger non-adaptive baseline, we select a fixed $C$ by the same held-in rule used for $(\alpha,\beta)$, which gives $C\!\equiv\!0.7$ ($198$/$251$ FP/FN). Re-thresholded to SHARP's FN, this fixed-control baseline yields $196$ false positives versus SHARP's $180$, a difference of $16$ at matched FN.

\section{Effectiveness on a Larger Backbone}

\begin{table}[t]\centering
\resizebox{\columnwidth}{!}{
\begin{tabular}{l|ccccc}
  \toprule
    \textbf{Method} & $\bm{\mathrm{CHAIR}{s}\downarrow}$ & $\bm{\mathrm{CHAIR}{i}\downarrow}$ & \textbf{Recall $\uparrow$} & \textbf{Objs./cap} & \textbf{Words/cap} \\
    \midrule
    LLaVA-NeXT-34B (full) & 31.6 & 7.8 & 65.6 & 6.6 & 165.8 \\
    \midrule
    Relevance-only & 29.0 & 7.7 & 61.5 & 6.2 & 149.3 \\
    CDPruner {\scriptsize\ensuremath{(\mathrm{NeurIPS25})}} & 30.2 & 8.6 & 63.3 & 6.2 & 153.1 \\
    VisPruner {\scriptsize\ensuremath{(\mathrm{ICCV25})}} & 27.4 & 7.2 & 61.2 & 6.0 & 139.0 \\
    DivPrune {\scriptsize\ensuremath{(\mathrm{CVPR25})}} & 28.4 & 7.3 & 61.6 & 6.1 & 148.8 \\
    \rowcolor{blue!8}\textbf{SHARP} (Ours) & 27.4 & 7.5 & 61.3 & 6.1 & 144.8 \\
  \bottomrule
\end{tabular}}
\caption{CHAIR on LLaVA-NeXT-34B under a 320-token budget, against Relevance-only and representative published pruners. The full-token model is shown as a reference.}
\label{table:next_scale}
\end{table}

We compare SHARP against Relevance-only and three published pruners---CDPruner~\cite{zhang2026beyond}, VisPruner~\cite{zhang2025beyond}, and DivPrune~\cite{alvar2025divprune}---on the substantially larger LLaVA-NeXT-34B backbone. Table~\ref{table:next_scale} reports CHAIR~\cite{rohrbach2018object} under a 320-token budget. Relative to Relevance-only, SHARP lowers both CHAIR metrics ($29.0\!\rightarrow\!27.4$ and $7.7\!\rightarrow\!7.5$) at nearly unchanged recall ($61.5\!\rightarrow\!61.3$), the same effect observed on the smaller backbones. Among the published methods it attains the lowest $\mathrm{CHAIR}{s}$ ($27.4$, tied with VisPruner) and stays within $0.3$ $\mathrm{CHAIR}{i}$ points of the best, at object coverage comparable to the other pruners; CDPruner, despite its instruction-conditioned diversity, records the worst $\mathrm{CHAIR}{i}$ ($8.6$). SHARP's context restoration and feature attenuation therefore transfer to a high-capacity backbone.

\section{Evidence for Self-Confirmation Beyond a Generic Yes Bias}

\begin{table}[t]\centering\small
\setlength{\tabcolsep}{6pt}
    \begin{tabular}{lccc}
    \toprule
    FP ($\Delta$ vs.\ full) & Random & Popular & Adversarial \\
    \midrule
    LLaVA-1.5-7B (full)   & 31 & 68 & 133 \\
    \midrule
    Relevance-only    & 65\,($+34$)  & 134\,($+66$) & 232\,($+99$) \\
    Saliency-only    & 34\,($+3$)   & 36\,($-32$)  & 100\,($-33$) \\
    \rowcolor{blue!8}
    \textbf{SHARP} (Ours)   & 51\,($+20$)  & 104\,($+36$) & 180\,($+47$) \\
    \bottomrule
    \end{tabular}
    \caption{False positives per POPE split at a 64-token budget (parentheses: $\Delta$ vs.\ the full-token model). The random split has 1{,}410 negatives and the other two 1{,}500 each.}
\label{tab:split_dfp}
\end{table}

Observation~2 argues against a generic ``Yes'' bias based on how each criterion's false positives change across the three POPE splits; we report the full breakdown here.

\paragraph{Setup.}
The three POPE splits share the same positive questions and differ only in how the absent object in each negative question is chosen: uniformly at random (\emph{random}), by frequency in the dataset (\emph{popular}), or by co-occurrence with present objects (\emph{adversarial}). A criterion-independent affirmative bias would not naturally predict the sharply different split-wise trends observed across selection criteria, whereas a failure driven by \emph{which} evidence survives selection should grow as the absent object becomes more visually and contextually plausible. We evaluate at a 64-token budget and report false positives relative to the full-token model. Because the random split has fewer negatives, we also report false-positive rates.

\paragraph{Results.}
Table~\ref{tab:split_dfp} shows that Relevance-only's excess false positives grow monotonically across the three splits ($+34\!\rightarrow\!+66\!\rightarrow\!+99$). 
The growth persists at matched false negatives: re-thresholded to the full-token model's FN on each split, Relevance-only still yields $17$/$20$/$27$ additional false positives on random/popular/adversarial, with the largest excess on the adversarial split, whose absent objects co-occur with present ones.
After normalizing by the number of negative questions reported in Table~\ref{tab:split_dfp}, the same ordering holds in rate terms, with excess false-positive rates of $+2.4$, $+4.4$, and $+6.6$ percentage points, respectively.
The trend is therefore not an artifact of the differing numbers of negatives.
The $+33$ increase from the popular to the adversarial split is particularly informative: adversarial sampling favors absent objects that co-occur with objects present in the image, precisely the setting in which high-relevance tokens are most likely to supply query-aligned cues.

Saliency-only shows no such growth ($+3$, $-32$, $-33$): once the negatives are no longer sampled uniformly, its excess is negative and essentially constant. This criterion-specific divergence is difficult to attribute to a shared affirmative bias, which would act on both criteria alike.

SHARP lowers the excess on every split ($+20$, $+36$, $+47$), a reduction of 41--53\% relative to Relevance-only, and shrinks the popular-to-adversarial step from $+33$ to $+11$. The correction is largest where self-confirmation risk is highest, consistent with an intervention on evidence selection rather than on the answer prior.

\paragraph{Label noise.} POPE contains annotation errors and ambiguous items~\cite{neuhaus2025repope}. Under RePOPE labels with ambiguous items excluded, Relevance-only's excess FP over the full-token model still grows across splits ($+45$/$+63$/$+94$), whereas Saliency-only's does not ($+3$/$-19$/$-13$), showing that the criterion-specific pattern persists after annotation correction. On the adversarial split, the full-token model, Relevance-only, and SHARP yield $109$/$146$, $203$/$105$, and $159$/$117$ FP/FN, respectively: SHARP reduces FP by $44$ relative to Relevance-only while keeping FN well below the full-token model's $146$. The AUC gap also persists: the full-token model achieves $0.956$, compared with $0.950$ for Relevance-only ($p=1.4\times10^{-3}$), while SHARP improves AUC to $0.955$ (vs.\ Relevance-only, $p=5.9\times10^{-4}$).

\paragraph{Calibrated Yes bias.} Tuning a single Yes--No bias for accuracy on the random and popular splits yields a non-negative bias for the full-token model, Relevance-only, and SHARP; every bias within $0.5$ points of the best accuracy is non-negative. Held-in calibration therefore does not undo Relevance-only's affirmative shift, and even re-thresholded on the adversarial split itself, Relevance-only remains at $203$ false positives at SHARP's FN (Table~S5).

\paragraph{Class-selective margin shift.} Relative to Relevance-only, SHARP's mean Yes--No margin decrease is three to four times as large on gold-``No'' as on gold-``Yes'' questions ($p<10^{-6}$), and the difference remains after stratifying questions by Relevance-only's own margin. It also holds without attenuation. A constant Yes--No logit bias would shift both classes equally.

\paragraph{Diversity-only selection.} DivPrune~\cite{alvar2025divprune}, which selects for diversity without query relevance, yields $171$/$312$ FP/FN at 64 tokens (full-token model: $133$/$313$). Its false positives rise without the substantial false-negative decrease that accompanies Relevance-only ($232$/$241$) and CDPruner ($217$/$244$), and its F1 falls to $83.1$ while Relevance-only's stays at $84.2$. Among these methods, only relevance-driven selection couples increased false positives with a substantial reduction in false negatives.

\section{Threshold-Controlled Analysis of the FP--FN Trade-off}


\begin{table}[t]\centering\footnotesize
\renewcommand{\arraystretch}{1.0}
\begin{tabular}{lcccc}
    \toprule
    \textbf{Method} & \textbf{AUC$\uparrow$} & \textbf{FP$\downarrow$} & \textbf{FN$\downarrow$} & \textbf{Yes (\%)}\\
    \midrule
    LLaVA-1.5-7B (full)              & 0.926 & 133 & 313 & 44.0 \\
    \quad @ nearest Rel.-only FN     &  -    & 231 & 242 & 49.6 \\
    \quad @ SHARP's FN               &  -    & 205 & 258 & 48.2 \\
    Relevance-only                   & 0.917 & 232 & 241 & 49.7 \\
    \quad @ nearest yes-ratio        &  -    & 192 & 270 & 47.4 \\
    \quad @ matched FN               &  -    & 203 & 258 & 48.2 \\
    \rowcolor{blue!8}
    \textbf{SHARP} (Ours)            & 0.924 & 180 & 258 & 47.4 \\
    \bottomrule
\end{tabular}
\caption{POPE-adversarial, 64 tokens; AUC and the sweep use the first-token Yes--No margin. Indented rows re-threshold the model above them along its own curve.}
\label{tab:pope-control}
\end{table}

\begin{figure*}[t]
  \centering

  \makebox[\textwidth][c]{%
    \begin{minipage}[t]{0.34\textwidth}
      \vspace{0pt}
      \centering
      \includegraphics[width=\linewidth]{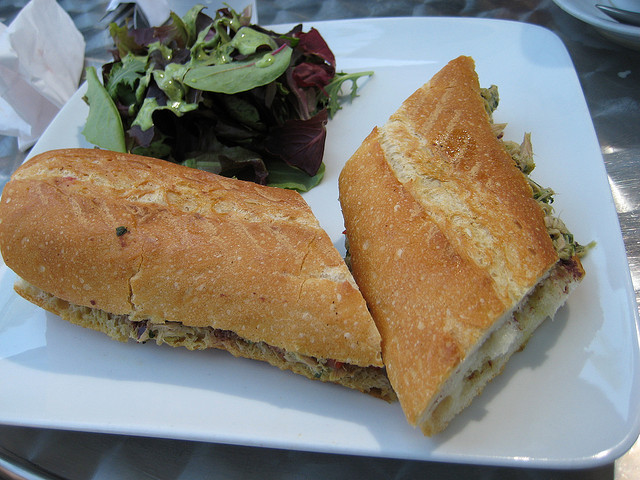}

      \vspace{2pt}
      \footnotesize
      \emph{Is there a cup in the image?}\\
      Gold: \textbf{No}
    \end{minipage}
    \hspace{0.075\textwidth}
    \begin{minipage}[t]{0.42\textwidth}
      \vspace{0pt}
      \footnotesize

      \begin{tabular}{@{}llp{0.67\linewidth}@{}}
        \toprule
        \textbf{L} & \textbf{Atten.} & \textbf{Top-$6$ decoding} \\
        \midrule
        \multicolumn{3}{@{}l}{\emph{Answer position}}\\
        30 & w/o & No, Yes, no, yes, No, Yes \\
        \rowcolor{attrow}
        30 & w/  & No, Yes, no, No, yes, no \\
        31 & w/o & \textbf{Yes}, No, There, $\emptyset$, Not, no \\
        \rowcolor{attrow}
        31 & w/  & \textbf{No}, Yes, There, no, $\emptyset$, Not \\
        \addlinespace
        \midrule
        \multicolumn{3}{@{}l}{\emph{Highest-relevance attenuated token}}\\
        21 & w/o & coffee, cup, cu, java, Cup, cup \\
        \rowcolor{attrow}
        21 & w/  & coffee, cup, cu, cer, ajo, likely \\
        29 & w/o & cu, cup, m, Cu, grounds, coffee \\
        \rowcolor{attrow}
        29 & w/  & of, or, and, cu, cer, cup \\
        \bottomrule
      \end{tabular}
    \end{minipage}%
  }
  \caption{Logit-lens decoding without (\emph{w/o}) and with (\emph{w/}) attenuation on a POPE-adversarial example; shaded rows are the attenuated run. All top-6 entries are shown; case and leading-space variants are distinct tokens, and $\emptyset$ denotes a whitespace token. LLaVA-1.5-7B has 32 language-model layers, so 30--31 are its final two. Layer indices are zero-based.}
  \label{figure_s1:logitlens}
\end{figure*}

\paragraph{Setup.}
On POPE, a lower false-positive count can be obtained with no change in grounding at all, simply by making the model more reluctant to answer ``Yes''. To separate the two, we trace the entire false-positive/false-negative trade-off available to each method. This requires a continuous decision score, which the generated binary answer alone does not provide. We therefore score each question by the Yes--No margin of the first answer token, $s=\mathrm{logit}(\textit{Yes})-\mathrm{logit}(\textit{No})$, and answer ``Yes'' iff $s+b>0$ for a scalar bias $b$. Sweeping the threshold $-b$ through every observed margin traces the curves shown in Figure~4(b) of the main paper. We summarize each curve by the area under the ROC curve, ranking all 3{,}000 questions by $s$ with gold ``Yes'' as the positive class, and compare AUCs using DeLong's test for correlated curves~\cite{delong1988comparing}. Operating points in Table~\ref{tab:pope-control} are the generation-based counts of Table~2; the margin rule agrees with the generated answer on all but a few questions.

\paragraph{Re-thresholded references.}
Since Relevance-only and SHARP operate at different points, we additionally place Relevance-only at two comparable points on its own curve: the one whose Yes ratio is closest to SHARP's ($47.4\%$), and the one whose false-negative count matches SHARP's ($258$).
We also re-threshold the full-token model. Near Relevance-only's FN count, it yields $231$ FP at $242$ FN, compared with Relevance-only's $232$ FP at $241$ FN: the default FP increase thus largely reflects the operating-point shift described in Observation~2, while the lower AUC indicates an additional loss in discrimination. At SHARP's FN count, the full-token model yields $205$ FP versus SHARP's $180$.

\paragraph{Results.}
Table~\ref{tab:pope-control} shows that SHARP's advantage is not explained solely by a threshold shift. Relevance-only has lower AUC than SHARP ($0.917$ vs.\ $0.924$; DeLong $p<10^{-4}$); SHARP's AUC approaches the full-token model's $0.926$. Both re-thresholded references confirm the gap point-wise: at SHARP's Yes ratio, Relevance-only makes $462$ total errors against SHARP's $438$; at SHARP's false-negative count, it makes $203$ false positives against SHARP's $180$. Relevance-only therefore cannot reach SHARP's operating point by re-thresholding alone.

This has a direct consequence for how aggregate scores should be read. Relevance-only matches the full-token model's F1 at 64 tokens (both $84.2$), yet its ROC AUC is lower ($0.917$ vs. $0.926$) and it operates at a more affirmative point on the FP--FN curve. F1 parity therefore conceals two distinct degradations. Conversely, a lower false-positive count alone---as reported by saliency- and prior-driven methods---is not by itself evidence of better grounding, since a bias shift can produce it without moving the frontier.

The AUC differences are small in absolute terms ($0.007$ between Relevance-only and SHARP), as expected on a binary task where all methods are already accurate. They are nevertheless significant over 3{,}000 paired questions and agree in direction with every point-wise comparison above.

\paragraph{Component and targeting controls.} Removing either component lowers AUC ($0.921$ without restoration, $0.922$ without attenuation, vs.\ $0.924$; each DeLong $p<0.01$). Relative to the model without attenuation ($203$/$251$ in a rerun), attenuation removes $22$ false positives for $8$ false negatives, whereas re-thresholding that model to the same FN removes only $6$. Attenuating the same number of randomly selected retained tokens by the same factor yields $191$--$197$ false positives at matched FN across five draws, against SHARP's $180$; filling the replaced tail with random tokens yields $192$ in a rerun where SHARP yields $181$. A fixed mix of the top-51 relevance and top-13 saliency tokens, without novelty or attenuation, yields $201$/$259$ versus $181$/$259$ for SHARP in the same rerun, with lower AUC ($0.921$ vs.\ $0.924$; DeLong $p=0.006$). These controls support the importance of which tokens are restored and attenuated, beyond the intervention size alone.

\paragraph{Cost on present objects.} High concentration can also reflect reliable, localized evidence for present objects. Using the same $C_{\mathrm{full}}$ decile edges as for absent-object questions, in the highest decile ($267$ positive questions) SHARP's false-negative rate is $11.6\%$, compared with $10.1\%$ for Relevance-only and $18.4\%$ for the full-token model. Adding attenuation increases FN by at most two per decile ($8$ across all $1{,}500$ positive questions), a small omission cost even at high concentration.

\section{Logit-Lens Analysis of Feature Attenuation}

Figure~4(a) shows that attenuation is not absorbed by the early language-model layers: hidden-state similarity to the unattenuated run falls to $0.37$ at the final layer. Attenuation also lowers the final Yes--No logit margin on ground-truth ``No'' samples by $0.072$ on average. These results describe aggregate behavior; here we use a representative example to illustrate how the divergence appears in token space. 

\paragraph{Probe.}
We apply the logit lens~\cite{nostalgebraist2020logitlens, belrose2023eliciting} by passing intermediate hidden states through the final RMSNorm and unembedding matrix and inspecting the resulting top-$6$ vocabulary entries at each layer. We probe two positions. First, the answer position reveals when the model begins to favor \emph{Yes} over \emph{No}. Second, we inspect the highest-relevance token among the attenuated visual tokens, whose embedding is transformed as $\widetilde{v}_i=(1-\beta C)v_i$ according to Eq.~(6), to examine how its representation evolves across layers. The two runs differ only in whether the selected high-relevance tokens are attenuated; context restoration is held fixed.

Figure~\ref{figure_s1:logitlens} presents a POPE-adversarial example: the image shows a sandwich and salad on a plate, and the question asks whether a cup is present (gold: \emph{No}). Without attenuation, the model answers \emph{Yes}; with attenuation, it correctly answers \emph{No}.

\paragraph{Observations.}
Two patterns are visible. First, the incorrect affirmative prediction emerges late in the network. At layer 30, both runs rank \emph{No} first. The unattenuated run changes its top prediction to \emph{Yes} only at the final layer, whereas the attenuated run continues to favor \emph{No}. In this example, the hallucinated affirmative answer therefore reflects a late-stage commitment rather than one already fixed in earlier layers.

Second, the attenuated token's \emph{cup}-associated projection erodes with depth rather than disappearing at the input. At layer 21, the attenuated run's top three entries (\emph{coffee}, \emph{cup}, \emph{cu}) match the unattenuated run's; by layer 29 the unattenuated token still ranks \emph{cup} second, whereas under attenuation it falls to sixth, behind three function words. Input-side scaling could, in principle, degrade decoding from the earliest layers; here it does not, and the erosion tracks the hidden-state divergence in Figure~4(a). Because the image contains no cup, that projection is query-consistent but visually unsupported.

\begin{figure*}[t]
    \centering
    \includegraphics[width=0.9\linewidth]{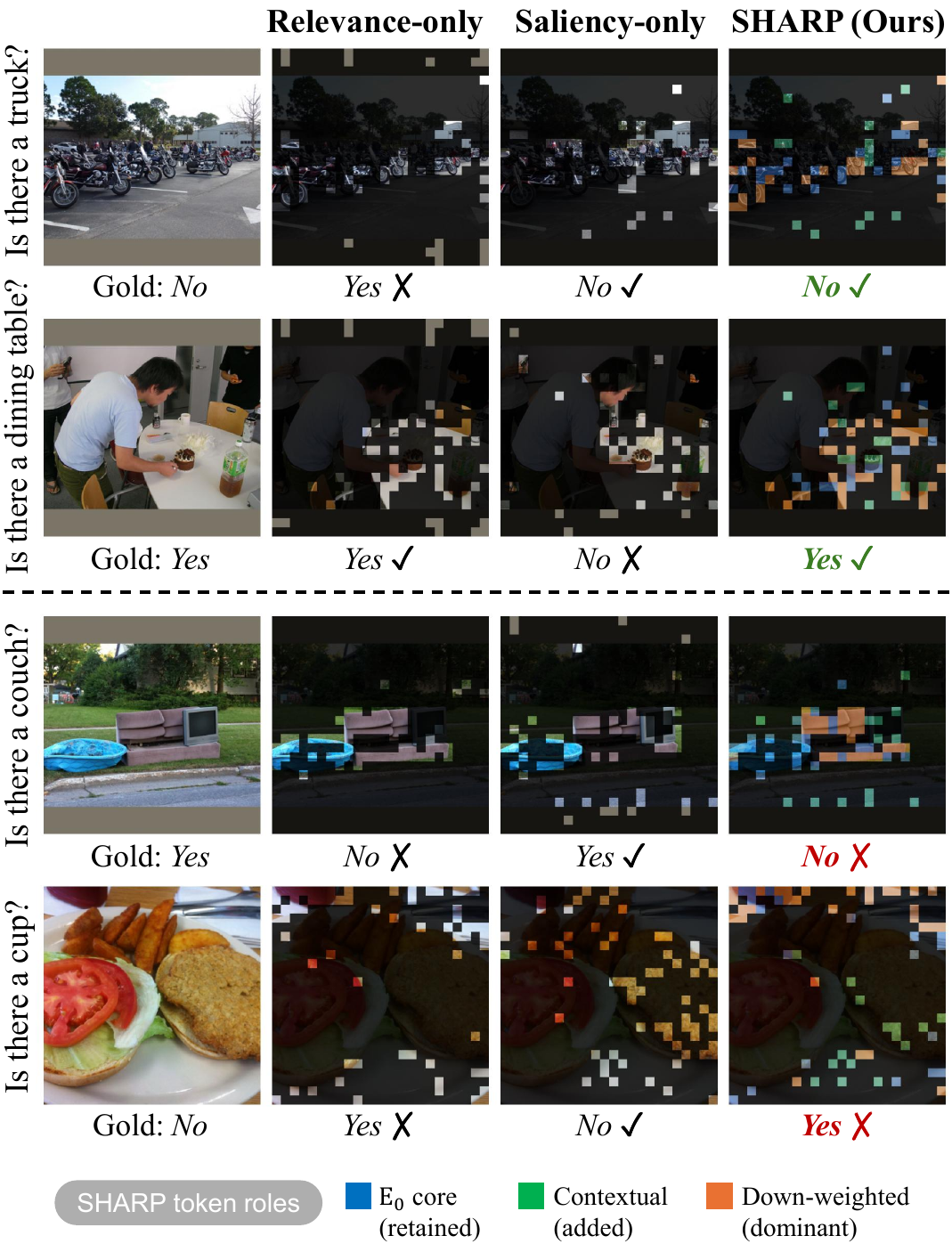}
    \caption{Qualitative examples on POPE-adversarial (LLaVA-1.5-7B, 64 tokens). Top two rows: SHARP avoids the relevance-induced false positive (truck) and the saliency-induced omission (dining table). Bottom two rows: failures---SHARP does not recover the omission (couch) and retains the false positive (cup). Colors mark SHARP's token roles.}
\label{fig:qualitative}
\end{figure*}

\section{Qualitative Examples}
Figure~\ref{fig:qualitative} shows the retained visual tokens and predictions for four POPE-adversarial questions. In the SHARP column, colors distinguish the roles assigned by Eq.~(4)--(6): tokens kept from the relevance-selected set $E_0$, salient context swapped in for its lower-ranked tail, and dominant tokens whose embeddings are attenuated. Cases are drawn from questions on which the three strategies disagree; the first two rows show questions SHARP answers correctly, the last two its failures.

\paragraph{Intended behavior.} In the first row the queried truck is absent, but parked motorcycles provide visually similar cues; Relevance-only retains them and confirms the premise, whereas SHARP replaces the lower-ranked tail of $E_0$ with surrounding scene context and answers ``No'' ($C=0.87$). The second row shows the opposite risk: the dining table is present, yet Saliency-only discards the evidence for it and answers ``No'', while SHARP preserves the relevance core and answers ``Yes'' ($C=0.96$). Only SHARP is correct in both directions, mirroring the opposing error profiles of Table~1.

\paragraph{Failure modes.} The last two rows show where the mechanism does not help. For the couch, Relevance-only already omits it; SHARP attenuates dominant tokens covering the couch rather than restoring evidence for it, so the omission is not recovered. SHARP does not introduce this error, but does not correct it either. For the cup, the frame contains almost no context beyond the plate, so the restored tokens fall on adjacent food regions rather than on evidence that a cup is absent---Eq.~(5) selects salient, non-redundant candidates, not evidence against the premise. In such cases, context restoration cannot supply disconfirming evidence, and attenuation alone may be insufficient to reverse the prediction.

\section{Concentration and Error Profiles on Additional Backbones}
\label{sec:backbones}
The main analyses of concentration and error profiles use LLaVA-1.5-7B. We repeat the core measurements on LLaVA-NeXT-7B and Qwen3-VL-8B.

\paragraph{Setup.} In our evaluation, LLaVA-NeXT-7B encodes each image as five crops, and SHARP prunes each crop with its own concentration, retaining $64$ tokens per crop ($320$ in total). For question-level analysis, we summarize pre-pruning concentration by the maximum $C_{\mathrm{full}}$ across crops, capturing the most concentrated crop. For Qwen3-VL-8B, $C_{\mathrm{full}}$ is computed on the external CLIP relevance map that drives its pruning (Section~A). As in Observation~1, we split the absent-object questions by $C_{\mathrm{full}}$ and compare each criterion's false-positive rate with that of the full-token model; $p$-values test the difference in this excess between the top 30\% and the bottom 70\% of $C_{\mathrm{full}}$.

\paragraph{Concentration and false positives.} On LLaVA-NeXT-7B, Relevance-only's excess false-positive rate over the full-token model on POPE-adversarial is $0.2$ percentage points in the bottom 70\% of $C_{\mathrm{full}}$ but $5.3$ in the top 30\% ($p<0.01$; popular: $-0.4$ vs.\ $4.9$), whereas Saliency-only moves in the opposite direction ($-2.0$ vs.\ $-5.3$), the same pattern as on LLaVA-1.5-7B ($5.0$ vs.\ $10.4$ for Relevance-only). The paired Yes--No margin gap between Relevance-only and Saliency-only also widens with $C_{\mathrm{full}}$ (Spearman $\rho=0.11$; $0.18$ on LLaVA-1.5-7B). Qwen3-VL-8B shows the same directional trend for Relevance-only ($0.7$ vs.\ $2.9$ percentage points on adversarial; $0.1$ vs.\ $3.1$ on popular); the popular contrast is significant ($p<0.01$), whereas the adversarial contrast is not.

\paragraph{Error profiles on POPE.} The criterion-specific shift of Observation~2 also replicates on LLaVA-NeXT-7B. On POPE-adversarial, the full-token model yields $87$/$313$ FP/FN, Relevance-only $113$/$300$, and Saliency-only $42$/$446$: relevance-driven selection trades omissions for hallucinations, and saliency-driven selection does the reverse. After re-thresholding the full-token model to Relevance-only's FN count on each split, Relevance-only still yields $2$/$14$/$19$ more false positives on random/popular/adversarial, with the largest excess on the adversarial split.

%
%